\documentclass[10pt]{article}
\usepackage[wide,nowritingstyle]{preprint}
\AtBeginDocument{\renewcommand{\mid}{\mathrel{|}}}
\usepackage{microtype}
\usepackage{subcaption}
\usepackage{algorithm,algorithmic}
\usepackage{mathtools,amsthm}
\usepackage{physics2}
\usephysicsmodule{ab}
\usepackage{multirow}
\usepackage{pgfplots}
\usepgfplotslibrary{groupplots}

\pgfplotscreateplotcyclelist{paper lines}{%
    blue!75!black, mark=*\\%
    red!75!black, dashed, mark=square*\\%
    green!50!black, dashdotted, mark=triangle*\\%
    orange!85!black, dotted, mark=diamond*\\%
}
\pgfplotsset{
    paper line plot/.style={
        width=0.9\linewidth,
        height=4.8cm,
        grid=major,
        grid style={dashed, gray!30},
        tick label style={font=\footnotesize},
        label style={font=\small},
        title style={font=\small},
        every axis plot/.append style={thick, mark size=1.8pt},
        cycle list name=paper lines,
        legend columns=2,
        legend style={draw=none, font=\small,
            /tikz/every even column/.append style={column sep=0.4cm}},
    },
    paper line group/.style={
        paper line plot,
        width=0.45\linewidth,
    },
    shared legend/.style={legend to name/.expanded=\PaperLineLegendName},
}

\newcounter{paperlineplot}
\newenvironment{lineplots}[1][]{%
    \stepcounter{paperlineplot}%
    \edef\PaperLineLegendName{paper-line-legend-\arabic{paperlineplot}}%
    \begin{tikzpicture}
    \begin{groupplot}[
        paper line group,
        group style={group size=2 by 1, horizontal sep=1.2cm},#1]
}{%
    \end{groupplot}
    \node[anchor=south, yshift=0.2cm]
        at (current bounding box.north)
        {\expandafter\pgfplotslegendfromname\expandafter{\PaperLineLegendName}};
    \end{tikzpicture}%
}

\usepackage{hyperref}
\usepackage[capitalize,noabbrev]{cleveref}

\theoremstyle{plain}
\newtheorem{theorem}{Theorem}[section]
\newtheorem{proposition}[theorem]{Proposition}

\theoremstyle{definition}

\theoremstyle{remark}

\logos{%
  \mbox{%
    \raisebox{-0.5\height}{%
      \includegraphics[height=0.30in,
        trim=465bp 80bp 490bp 75bp,clip]{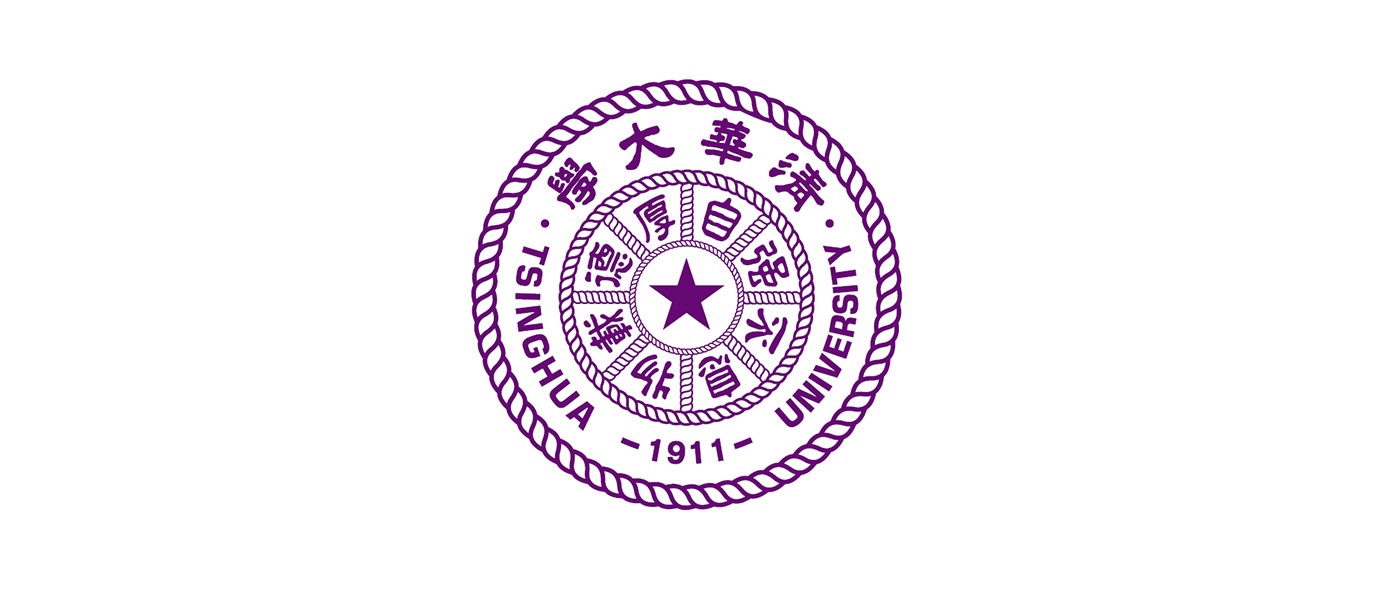}}%
    \hspace{7pt}%
    \raisebox{-0.5\height}{%
      \includegraphics[height=0.32in,
        trim=0bp 0bp 0bp 120bp,clip]{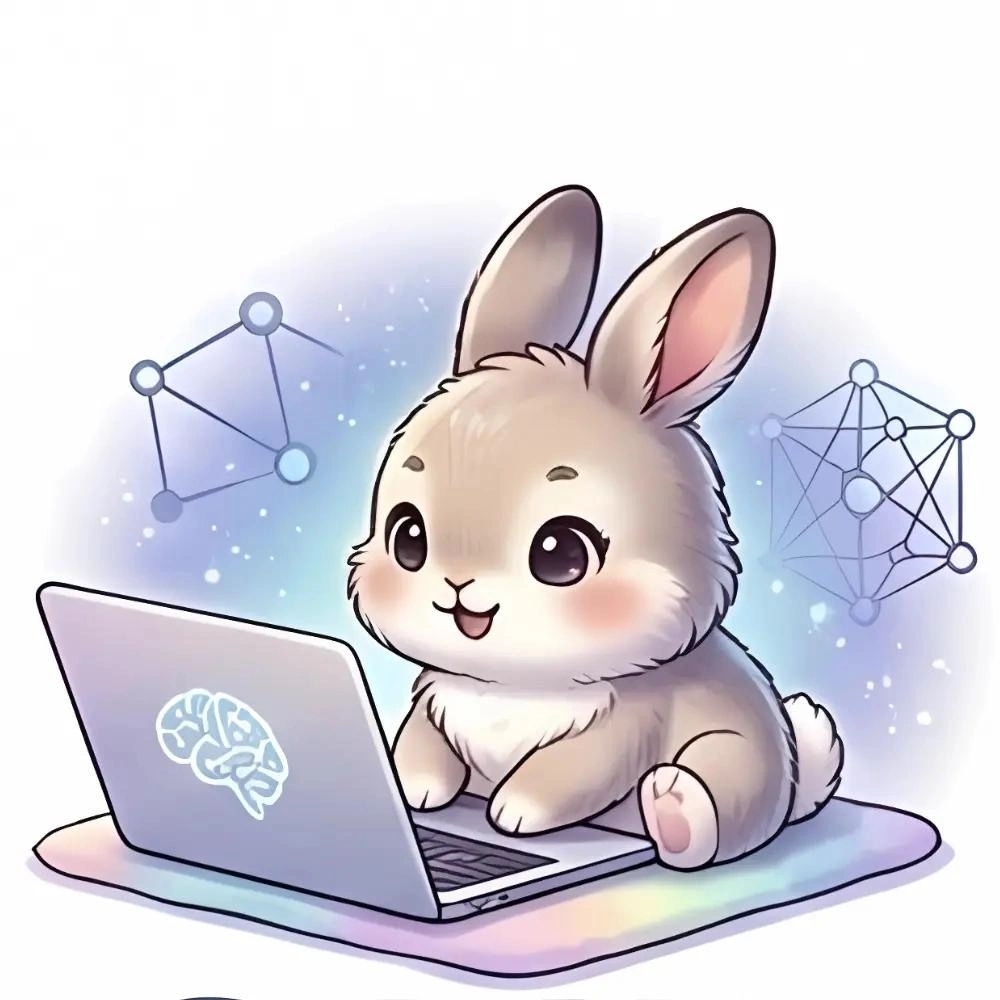}}%
    \hspace{7pt}%
    \raisebox{-0.5\height}{%
      \fontfamily{Montserrat-LF}\fontseries{medium}\fontshape{n}%
      \fontsize{10.5}{12}\selectfont\color{accent}%
      \textls[10]{\groupname}}%
  }%
}

\title{Variance Reduction in LLM Evaluation\\via Unbiased Adaptive Allocation}
\author[1,2,*]{Hao Hu}
\author[2]{Xander Xu}
\author[2]{Jin Hao}
\author[1,\dagger]{Jia Li}
\affiliation[1]{College AI, Tsinghua University, China}
\affiliation[2]{Alibaba Group, China}
\authornote[*]{Work done during internships at Alibaba Group.}
\date{\today}
\metadata[Code]{\url{https://github.com/THU-Agent/efficient-agent-eval-pub}}
\metadata[Corresponding author]{$^{\dagger}$\,\email{jia\_li@mail.tsinghua.edu.cn}}
\runninghead{Variance Reduction in LLM Evaluation}
\hypersetup{
  pdftitle={Variance Reduction in LLM Evaluation via Unbiased Adaptive Allocation},
  pdfauthor={Hao Hu, Xander Xu, Jin Hao, Jia Li}
}

\begin{document}
\maketitle

\newcommand{\bern}{\operatorname{bern}}
\newcommand{\J}{\mathcal J}
\newcommand{\E}{\mathbb E}
\newcommand{\F}{\mathcal F}
\newcommand{\N}{\mathcal N}
\newcommand{\eps}{\varepsilon}
\newcommand{\argmin}{\operatorname*{arg\,min}}
\newcommand{\var}{\operatorname{var}}
\newcommand{\cov}{\operatorname{cov}}
\newcommand{\KL}[2]{\operatorname{KL}\ab(#1 \,\|\, #2)}

\begin{abstract}
    Evaluating large language models (LLMs) involves both response stochasticity and high repeated-sampling costs, making variance reduction under a fixed budget a practical challenge. A common approach is Neyman allocation and its variants, which assign more samples to high-variance items. However, these methods rely on initial exploratory sampling to estimate per-item variances, which is often inaccurate under tight budgets; meanwhile, maintaining unbiasedness under conventional weighting schemes easily leads to uneven within-item weights. To address these issues, we propose Multi-Model Neyman Allocation (MMNA), an IRT-based three-stage Neyman allocation method. By jointly modeling items and models, MMNA improves variance estimation accuracy and introduces a dynamic weighting strategy that mitigates within-item weight imbalance while strictly preserving unbiasedness. Across multiple models and benchmarks under a tight budget of $8$ samples per item, MMNA reduces mean squared error (MSE) on average by over $10\%$ compared to the strongest baseline and by about $20\%$ compared to uniform sampling in both warm-start and cold-start settings.
\end{abstract}

\section{Introduction}

With the rapid progress of large language models (LLMs) and agents, accurate and reliable benchmarks (such as MMLU\citep{hendrycks2021measuringmassivemultitasklanguage}, AIME\citep{MAAAIME}, and Terminal-Bench\citep{merrill2026terminalbenchbenchmarkingagentshard}) have become essential for model selection and algorithmic development. However, the stochasticity of LLMs causes noticeable score fluctuations over finite runs, so evaluations are typically repeated and averaged to reduce variance. The sample requirement grows sharply when comparing closely matched models. For example, \citet{kotawala2026resolutiondiagnosticspairedllm} show that distinguishing two models separated by about one percentage point in accuracy can require thousands or even tens of thousands of paired observations. Meanwhile, multi-turn interaction and tool use in long-horizon agent tasks greatly increase per-item cost. On Terminal-Bench 4.0, the average API cost of a single run per item exceeds \$1 for many models and even surpasses \$10 for several frontier models \citep{artificialanalysis2026terminalbench4,merrill2026terminalbenchbenchmarkingagentshard}. Together, these two factors cause the cost of high-precision evaluation to escalate quickly. Complementary to lowering the cost per run, we focus on improving estimation precision under limited samples. Given a fixed item pool and total sampling budget, we study how to allocate repeated sample counts and weights across items to minimize evaluation variance while keeping the estimate unbiased.

A classic way to reduce the variance of an unbiased estimator through budget allocation is Neyman allocation \citep{neyman1934two}, which assigns sample counts to items in proportion to their standard deviations. When true variances are known, it minimizes variance among per-item sample-mean estimators and serves as an ideal reference called \emph{oracle Neyman allocation}. When variances are unknown, two-stage Neyman allocation \citep[e.g.][]{Hahn01012011,blackwell2023batch} spends part of the budget evaluating every item uniformly to estimate variances and then allocates the remaining budget accordingly. Because second-stage sample counts depend on first-stage outcomes, simply pooling samples from both stages and taking their mean breaks unbiasedness. A standard unbiased solution computes per-item sample means separately for each stage and combines them with preset fixed weights. This approach has also been applied to LLM evaluation, as in Hierarchical Bayesian Neyman (HBN) \citep{shen2026speculativeevaluationstochasticllms}, which shares information across items through a Bayesian approach to improve variance estimation.

Under a finite budget, however, such two-stage methods still face two limitations. On one hand, relying solely on the target model's responses makes it difficult to estimate per-item variances accurately when each item has only a few initial observations. Prior work has shown that Neyman allocation based on empirical variance estimates can even underperform uniform allocation in this small-sample regime \citep{cai2024performanceneymanallocationsmall}. On the other hand, preset fixed first-stage weights prevent variance information gathered during early sampling from updating the weights of subsequent early observations, and the unbiasedness constraint forbids revising earlier weights retroactively. These preset weights can poorly match each item's final sampling proportion and introduce extra variance from uneven within-item weights, which is especially pronounced under tight budgets where first-stage samples make up a large share. Reducing evaluation variance therefore hinges on two key challenges: predicting per-item variances more accurately from limited observations and applying those predictions earlier to early-stage weighting and subsequent budget allocation.

To address these challenges, we propose Multi-Model Neyman Allocation (MMNA), a strictly unbiased adaptive sampling and weighting method. To tackle the first challenge, MMNA uses the correlation across models evaluated on the same item pool to improve per-item variance prediction. Specifically, MMNA adopts a multidimensional Item Response Theory (IRT) model to jointly learn latent representations of models and items. It combines historical response records from other models with accumulating observations from the target model to dynamically predict the target model's accuracy and response variance on each item. This idea also extends naturally to the cold-start multi-model setting without historical logs, where models evaluated jointly share observations to keep updating variance predictions.

To address the second challenge, MMNA applies these continually updated variance predictions during early sampling. Because post-hoc reweighting breaks unbiasedness, we follow the principle of predictable weighting to build a class of unbiased policies where both the next item to evaluate and its weight are determined before sampling using only previously collected information. This rule decouples estimation unbiasedness from prior modeling assumptions so that prediction errors only affect allocation efficiency and never introduce bias. Within this framework, we design a three-stage procedure that first calibrates the model representation with a small set of target observations, then refines the representations over multiple passes while updating weights round by round, and finally allocates the remaining budget and weights using the updated variance estimates. For this three-stage algorithm under a general known prior, we also characterize the convergence rate at which its expected variance approaches that of an oracle policy under the same sampling constraints as the number of historical models and the benchmark size grow.

We evaluate MMNA on $8$ public benchmarks covering diverse tasks and $9$ frontier models. Across all tested budgets, MMNA achieves a lower average MSE across benchmarks than all compared baselines. Under a tight budget of $8$ samples per item on average, it reduces MSE by about $21\%$ relative to uniform sampling and by about $14\%$ relative to the strongest baseline HBN. To reach the same estimation accuracy as uniform sampling, MMNA saves $16\%$ to $26\%$ in expected token cost. In the cold-start multi-model setting without historical logs, it also reduces MSE by about $20\%$ relative to uniform sampling at the same budget, showing consistent practical gains.

Our main contributions are summarized as follows:
\begin{itemize}
    \item We construct a strictly unbiased three-stage allocation framework based on predictable weighting and instantiate it with a cross-model IRT model as the MMNA algorithm.
    \item Under a general known prior, we characterize the convergence rate at which the expected variance of the three-stage algorithm approaches that of an oracle policy under the same sampling constraints as the number of historical models and the benchmark size grow.
    \item We empirically validate the effectiveness of MMNA across multiple public benchmarks and frontier models.
\end{itemize}

\section{Related Work}

\subsection{Efficient LLM Evaluation and Sampling Budget Allocation}

Research on lowering the cost of LLM and agent evaluation mainly follows three directions: reducing the number of evaluated items, lowering the cost per run, and allocating repeated-sampling budgets. The first two directions are either non-overlapping with or complementary to our full-benchmark repeated-sampling problem. Methods that reduce the number of evaluated items aim to estimate full-dataset performance from a small set of items through static representative subsets \citep{polo2024tinybenchmarksevaluatingllmsfewer,ayyad2026trajectoryawarebenchmarksubsetselection} or online adaptive item selection \citep{li2026adaptive,huang2026proevalproactivefailurediscovery}. Along the same lines, many methods use a large pool of proxy predictions to refine estimates from a small number of ground-truth evaluations and reduce estimation error \citep{angelopoulos2023predictionpoweredinference,angelopoulos2024ppiefficientpredictionpoweredinference,chen2026efficientinferencenoisyllmasajudge}, or dynamically construct valid confidence intervals during evaluation \citep{zhou2026celeuscertifiableefficientllm}. However, these item-reduction approaches mainly target settings where the budget is smaller than the benchmark size. Prior work has shown that as the number of evaluated items approaches the benchmark size, the advantage of subset selection over uniform sampling diminishes and can even reverse \citep{yauney2026reliablelanguagemodelmicrobenchmarking}. Recent work on lowering per-run cost focuses primarily on long-horizon agents. These methods predict final outcomes early from partial trajectories and use confidence thresholds or sequential hypothesis testing to terminate runs early at a given accuracy level and save cost \citep{shi2026earlyevalcheaperagentevaluation,sadhuka2026evaluatorreliableagentverifiers,yao2026rolloutendsearlyterminal}.

Most closely related to our work are repeated-sampling budget allocation methods. Classical Neyman allocation \citep{neyman1934two} and its two-stage extension \citep[e.g.][]{Hahn01012011,blackwell2023batch} (detailed in Appendix~\ref{subsubsec:baseline_implementations}) form the basis of this line of work. Under a finite budget, however, small-sample empirical variance estimates often suffer from large errors and can even cause two-stage Neyman allocation to underperform uniform sampling \citep{cai2024performanceneymanallocationsmall}. Another class of adaptive methods updates the allocation policy online during sampling (such as Clip-OGD \citep{dai2023clipogdexperimentaldesignadaptive} and TS-Neyman \citep{morikawa2026tsneymanposteriorsamplingadaptive}) to converge asymptotically to the oracle policy as the sample size grows, but these designs mainly target regimes with a relatively generous budget per stratum. In LLM evaluation, HBN improves two-stage variance estimation by sharing information across items through a hierarchical Bayesian model \citep{shen2026speculativeevaluationstochasticllms}, yet it still relies only on observations from the target model and remains constrained by fixed first-stage weights. In contrast, our work focuses on tight per-item budgets. We use cross-model information to improve variance prediction from limited observations and apply a predictable weighting policy to dynamically adjust early sample weights and budgets, reducing estimation variance while preserving unbiasedness.

\subsection{Item Response Theory}

Originating in psychometrics, IRT models response accuracy by jointly representing latent abilities and item parameters \citep{cai2016item}. In NLP evaluation, it is widely used to provide more fine-grained analysis of models and items than aggregate accuracy \citep{lalor-etal-2016-building,rodriguez-etal-2021-evaluation}. In recent LLM studies, IRT has also been used to predict per-item accuracy to assist overall performance estimation \citep{polo2024tinybenchmarksevaluatingllmsfewer,ge2026agentpsychometricstasklevelperformance}, or combined with more expressive predictors to support model routing and performance prediction on new benchmarks \citep{chen2025learning}. In our work, we use IRT solely as an auxiliary variance estimator to guide repeated-sampling allocation, while guaranteeing the unbiasedness of the final estimate strictly through the predictable weighting policy rather than the IRT modeling assumptions.

\section{Problem Statement}

To introduce our method, we first formalize the problem of efficient LLM evaluation. For each model $m$ and question $q$, let $p_{m,q}$ denote the underlying probability of a correct response. Sampling a model--question pair $(m,q)$ yields an observation $Y\sim\operatorname{Bern}(p_{m,q})$, where $P(Y=1)=p_{m,q}$ and $P(Y=0)=1-p_{m,q}$. Our goal is to estimate the average accuracy of model $m$ on a dataset of $n$ questions $\{q_1,\dots,q_n\}$, with a budget of $s=bn$ samples. We also have access to observations from $M$ other models $\{m_1,\dots,m_M\}$, each sampled $b'\ge b$ times on every question: $Y'_{i,j,k}\sim\operatorname{Bern}(p_{m_i,q_j})$. All sampling observations are mutually independent. For simplicity, we write $p_i=p_{m,q_i}$.

We seek a sampling policy and an estimation rule. At sampling step $t$, the policy $\pi_t:(Y',Y_{<t})\to\{1,\dots,n\}$ selects a question and receives an observation $Y_t\sim\operatorname{Bern}(p_{\pi_t(Y',Y_{<t})})$. The estimation rule $\mathcal{J}:(Y',Y)\to\mathbb{R}$ produces an estimate of the model's average accuracy. Our objective is to minimize the mean squared error subject to unbiasedness, so that the estimator does not systematically overestimate or underestimate the target model's average accuracy. Let $\mu=\frac{1}{n}\sum_{i=1}^{n}p_i$. We seek
$$
\begin{aligned}
\min_{\pi,\mathcal{J}} \quad
& \mathbb{E}(\mathcal{J}(Y',Y|_\pi)-\mu)^2 \\
\text{subject to} \quad
& \mathbb{E}\mathcal{J}(Y',Y|_\pi)=\mu.
\end{aligned}
$$
Both expectations are taken over the policy's internal randomness and the randomness of the sampling observations.

For example, a simple unbiased baseline is to sample each question $b$ times and average all observations. This corresponds to the sampling policy $\pi_t=(t\bmod n)+1$ and the estimation rule $\mathcal{J}(Y',Y)=\frac{1}{bn}\sum_{t=1}^{bn}Y_t$.
\section{Methods}

To address the two core challenges raised in the introduction, we need to predict per-item variances more accurately from limited observations and apply the estimated variances earlier to sample weighting and budget allocation. Because dynamically adjusting weights during sampling can break unbiasedness, we first establish a general class of unbiased strategies based on predictable weighting and derive its MSE objective to define the design space for our algorithm (Section~\ref{subsec:unbiased_estimation_class}). Within this space, we introduce an abstract latent prior to model available observations in a unified manner and present a three-stage Neyman allocation algorithm based on posterior updates. It dynamically assigns weights round by round during early sampling to mitigate within-item weight imbalance and allocates the remaining budget effectively (Section~\ref{subsec:3stage_neyman}). To supply this algorithm with accurate small-sample variance predictions, we instantiate the prior with an IRT model that leverages latent structural information across items and models, yielding our MMNA algorithm (Section~\ref{subsec:irt_prior}). Finally, we extend MMNA to the cold-start setting of simultaneous multi-model evaluation to demonstrate the generality of our framework (Section~\ref{subsec:cold_start}).

\subsection{Unbiased Estimation with Predictable Weights}
\label{subsec:unbiased_estimation_class}

Building on predictable weighting principles in adaptive estimation \citep[e.g.,][]{hadad2021confidenceintervalspolicyevaluation}, we formulate a class of sampling and estimation strategies that preserve unbiasedness under adaptive budget allocation. Each observation is assigned a nonnegative weight before it is observed, and the weights assigned to each question must sum to one.

Let $s=bn$ denote the total sampling budget. At step $t$, let $I_t\in\{1,\dots,n\}$ be the selected question, $a_t$ its observation weight, and $Y_t$ the observed response. Let $\F_0$ contain the initial information, including the auxiliary observations, and define $\F_t=\sigma(\F_0,Y_1,\dots,Y_t)$. Both $I_t$ and $a_t$ must be $\F_{t-1}$-measurable, and the response satisfies $Y_t\mid\F_{t-1}\sim\operatorname{Bern}(p_{I_t})$.

Within this class, minimizing the mean squared error is equivalent to
\begin{align}
    \min \quad& \frac{1}{n^2}\E\sum_{t=1}^{s}a_t^2p_{I_t}(1-p_{I_t})\label{eq:optimize_object}\\
    \text{subject to}\quad
    & \sum_{t=1}^{s}[I_t=i]a_t=1\notag\\
    & I_t\in\{1,\dots,n\},\quad a_t\ge 0\notag\\
    & I_t \text{ and } a_t \text{ are } \F_{t-1}\text{-measurable}\notag
\end{align}
Here, the minimization is over adaptive rules for selecting questions and assigning weights. The resulting estimator is $\widehat\mu=\frac{1}{n}\sum_{t=1}^{s}a_tY_t$.

\begin{proposition}
For every fixed response-probability vector $\mathbf p\in[0,1]^n$, any strategy satisfying the above conditions yields an unbiased estimator of $\mu$.
\end{proposition}

\begin{proof}
Let $X_0=0$ and $X_t=\sum_{k=1}^{t}a_k(Y_k-p_{I_k})$. Since $a_t$ and $I_t$ are $\F_{t-1}$-measurable,
$$
\E(X_t-X_{t-1}\mid\F_{t-1})=a_t\ab(\E(Y_t\mid\F_{t-1})-p_{I_t})=0
$$
Thus, $(X_t)_{t=0}^{s}$ is a martingale and $\E X_s=0$. The per-question weight constraints imply that
$$
\widehat\mu-\mu=\frac{1}{n}\sum_{t=1}^{s}a_t(Y_t-p_{I_t})=\frac{X_s}{n},
$$
has $0$ expectation. Moreover, orthogonality of the martingale increments gives the formula for variance
$$
\E(\widehat\mu-\mu)^2=\frac{1}{n^2}\E X_s^2=\frac{1}{n^2}\E \sum_{t=1}^{s}a_t^2p_{I_t}(1-p_{I_t})
$$
\end{proof}

This framework includes uniform sampling and fixed-weight two-stage Neyman allocation as special cases(refer to Appendix~\ref{subsubsec:2stage_neyman_representation}) while generalizing them to support adaptive sampling and dynamic weighting.

\subsection{Three-Stage Neyman Allocation under an Assumed Prior}
\label{subsec:3stage_neyman}

Section~\ref{subsec:unbiased_estimation_class} defines the feasible space of unbiased estimators and the MSE objective \eqref{eq:optimize_object}. We still need to construct a specific strategy within this class to minimize estimation variance. To this end, we introduce an abstract latent-variable prior model for the response probabilities so that available observations can be used to update per-question variance predictions. Specifically, we assume that each model $m$ has a latent representation $r_m\in\mathcal R_m$ with prior $\pi_m$ and each question $q$ has a latent representation $r_q\in\mathcal R_q$ with prior $\pi_q$. All latent representations are mutually independent. Given these representations, the response probability is $p_{m,q}=p(r_m,r_q)$. For a fixed model and question set, we write $p_i=p_{m,q_i}$ for brevity.

Under this prior, we extend two-stage Neyman allocation into a three-stage scheme to address noisy small-sample variance estimates and mismatched static early-stage weights. First, we collect a small number of initial samples to initialize $r_m$. This provides an initial posterior distribution over the response probabilities and yields expected variances for all questions. Next, we sample all questions uniformly over multiple rounds to estimate per-question variances more accurately. In each round, we determine the observation weights using the variance estimates from previous rounds so that early weights stay close to each question's expected weight share. Finally, we use the updated posterior variance estimates to allocate the remaining budget and weights across all questions.

To formalize these dynamic weighting and budget allocation rules, we define $z_{t,i}=\sqrt{\mathbb E(p_i(1-p_i)\mid\F_{t-1})}$ before sampling step $t$ as the square root of the posterior expected response variance for question $i$. We also let $w_{t,i}=1-\sum_{j<t}[I_j=i]a_j$ denote the remaining weight to be allocated to question $i$. Suppose each question must be sampled at least $k$ times out of the remaining budget $s-t+1$ with $nk\le s-t+1$, and suppose each question divides its remaining weight $w_{t,i}$ equally across its $c_i$ planned future samples. Following the MSE objective \eqref{eq:optimize_object}, the optimal integer budget allocation under the current posterior is defined as
\begin{equation}
(c_{t,k,1},\dots,c_{t,k,n})\in \argmin_{\substack{c\in\mathbb Z^n,~c_i\ge k\\ \sum_{i=1}^{n}c_i=s-t+1}} \sum_{i=1}^{n}\frac{w_{t,i}^2z_{t,i}^2}{c_i}
\label{eq:budget_allocation}
\end{equation}
When $k-1$ rounds of second-stage uniform exploration and the third-stage allocation remain, \eqref{eq:budget_allocation} gives the expected remaining sample count $c_{t,k,i}$ for each question under the current posterior. This naturally yields $c_{t,k,i}^{-1}w_{t,i}$ as the expected equal weight share for each future sample. This integer optimization problem can be solved exactly by a greedy algorithm. We first assign $k$ samples to each question and then allocate the remaining budget one sample at a time to the question with the largest marginal gain $\frac{w_{t,i}^2z_{t,i}^2}{c_i(c_i+1)}$, where $c_i$ is its current sample allocation.

We introduce hyperparameters $k_0\le n$ and $k_1\le b-2$ to control the sample size in each stage. The three-stage algorithm proceeds as follows:

\begin{enumerate}
    \item Select $k_0$ questions uniformly at random without replacement, sample each once, and assign each observation weight $b^{-1}$. The value $b^{-1}$ is the appropriate initial weight without using a prior.
    \item Perform $k_1$ rounds and sample every question once per round. In round $j\in\{0,\dots,k_1-1\}$, let $t_j=k_0+jn+1$ and use only the information in $\F_{t_j-1}$ available at the start of the round to assign the observation from question $i$ weight $c_{t_j,k_1-j+1,i}^{-1}w_{t_j,i}$.
    \item Let $t_{k_1}=k_0+k_1n+1$. Sample question $i$ a total of $c_{t_{k_1},1,i}$ times and distribute its remaining weight equally across these observations, assigning each weight $c_{t_{k_1},1,i}^{-1}w_{t_{k_1},i}$.
\end{enumerate}

A few additional remarks are noteworthy here. Although historical evaluation observations $Y'$ from other models do not appear explicitly in the algorithm, they are incorporated into the posterior expected response variances, so $z$ depends on $Y'$. In addition, the number of samples per question in the first two stages is predetermined, so the sampled questions in these stages do not depend on prior sampling outcomes. We can therefore move all sampling for the first two stages to the beginning of the algorithm, and then sequentially determine the weights and observe the corresponding outcomes in the logical order using only preceding information. Under this equivalent reformulation, all sampling in the first two stages can be completed in parallel at once. Similarly, once we observe all outcomes from the first two stages and determine the sample counts for each question, we can collect all third-stage samples in parallel. Therefore, the entire algorithm requires only a single synchronization point at execution time, barely affecting parallelism and introducing minimal synchronization overhead.

%

\begin{proposition}
Suppose the latent representations $r_m$ and $r_q$ follow discrete distributions with finite Shannon entropy and satisfy $\mathbb{E}_{m,q}\ab(p(r_m,r_q)(1-p(r_m,r_q)))>0$. For fixed average per-question budget $b\ge 2$, stage parameter $0\le k_1\le b-2$, and $k_0=\lfloor n^{2/3}\rfloor$, the ratio of the expected variance of our three-stage Neyman allocation algorithm to that of the optimal integer Neyman allocation with at least $k_1+1$ samples per question is bounded by $1+O\ab(n^{-1/3}+(M+1)^{-1/2})$.
\end{proposition}

The proof is provided in Appendix~\ref{sec:theorem}. Furthermore, the appendix discusses the case where the latent representations are continuous but can be approximated with finite information and controllable error in the resulting response distribution, showing that this setting is still governed by a slightly weaker bound.

\subsection{Prior Modeling with IRT}
\label{subsec:irt_prior}

We adopt a two-parameter multidimensional IRT model\citep{cai2016item} that jointly embeds models and questions to capture cross-model and cross-question response structure, thereby specifying the prior model for the algorithm in Section~\ref{subsec:3stage_neyman}. Each model $m$ has a latent representation $r_m=(\theta_m,\eta_m)$, and each question $q$ has a latent representation $r_q=(\alpha_q,\beta_q)$. Here, $\theta_m$ and $\alpha_q$ are $d$-dimensional vectors capturing multi-dimensional model capabilities and question discriminations. The scalars $\eta_m$ and $\beta_q$ represent the overall model capability offset and question difficulty offset. The components of $\alpha_q,\beta_q,\theta_m,\eta_m$ mutually independently follow zero-mean normal distributions with fixed prior standard deviations $\sigma_\alpha,\sigma_\beta,\sigma_\theta,\sigma_\eta$, respectively. Under this prior model, the response probability is defined as
$$
p_{m,q}\triangleq \sigma\ab(\alpha_q\cdot\theta_m+\beta_q+\eta_m),
$$
where $\sigma(x)=(1+\exp(-x))^{-1}$ is the sigmoid function.

Let $s_{m,q,0}$ and $s_{m,q,1}$ denote the numbers of observed outcomes equal to $0$ and $1$, respectively, for model--question pair $(m,q)$. Taking $\theta,\alpha,\beta,\eta$ as the optimization variables, we obtain the following log-posterior objective:
\begin{equation}
\begin{aligned}
\mathcal L
=&C+\sum_{m,q}\ab(s_{m,q,1}\log p_{m,q}+s_{m,q,0}\log\ab(1-p_{m,q}))\\
&-\frac{1}{2\sigma_\theta^2}\sum_m\|\theta_m\|^2-\frac{1}{2\sigma_\eta^2}\sum_m \eta_m^2\\
&-\frac{1}{2\sigma_\alpha^2}\sum_q\|\alpha_q\|^2-\frac{1}{2\sigma_\beta^2}\sum_q\beta_q^2
\end{aligned}
\label{eq:likelyhood_probability}
\end{equation}
Here, $C$ is a constant independent of the optimization variables. The sum in the first line is the log-likelihood of the observations, while the remaining terms arise from the prior distributions and can also be interpreted as regularization terms.

To avoid integration over the full high-dimensional posterior distribution, we use a maximum a posteriori (MAP) approximation. Before sampling step $t$, we use the L-BFGS algorithm \citep{liu1989limited} (implemented via SciPy's L-BFGS-B solver without bound constraints) to maximize the objective above based on the observations in $\F_{t-1}$. Let $p^*_{t,i}$ denote the response probability for the target model on question $i$ evaluated at the estimated latent variables. We then approximate the posterior expected response variance by $p^*_{t,i}(1-p^*_{t,i})$, yielding
\begin{equation}
z_{t,i}=\sqrt{\E(p_i(1-p_i)|\F_{t-1})}\approx \sqrt{p^*_{t,i}(1-p^*_{t,i})}
\label{eq:estimate_std}
\end{equation}
The selection of $d$ and the prior standard deviations are detailed in Section~\ref{subsubsec:hyper_selection}.

Substituting this approximation into the three-stage Neyman allocation algorithm introduced in Section~\ref{subsec:3stage_neyman} yields our Multi-Model Neyman Allocation (MMNA) algorithm. The pseudocode is provided in Algorithm~\ref{alg:three_stage_neyman_irt}.

\subsection{Cold Start: Evaluating Multiple Models Simultaneously}
\label{subsec:cold_start}

%
%
%

Evaluating multiple models simultaneously from scratch is a common cold-start evaluation setting. We aim to evaluate $M$ models $m_1,\dots,m_M$ simultaneously on a benchmark of $n$ questions $\{q_1,\dots,q_n\}$. Our goal is to estimate the average accuracy $\widehat\mu_j=\frac{1}{n}\sum_{i=1}^{n}p_{m_j,q_i}$ of each model and minimize the average MSE across all $M$ models. Each model has an independent sampling budget of $s=bn$ that cannot be transferred across models. Unlike the warm-start setting discussed earlier, no historical evaluation records from other models are available. However, we can evaluate these $M$ models together and share their observations so that every model can estimate variances and allocate its budget more effectively.

Because the first two stages of the warm-start algorithm can be sampled in advance, we first collect the Stage~1 and Stage~2 samples for all $M$ models and denote them by $Y^{(1,2)}_{j}$ for $j\in\{1,\dots,M\}$. For model $m_j$, we treat the first two stages of samples from all other models as its historical observations $Y'_j=Y^{(1,2)}_{-j}=\bigcup_{j'\neq j}Y^{(1,2)}_{j'}$. Using $Y'_j$, we then run the warm-start procedure for model $m_j$ to process the first two stages of observations and weights, execute Stage~3, and estimate its overall accuracy. Specifically, the cold-start MMNA algorithm proceeds as follows:

\begin{enumerate}
    \item For each model $m_j$, collect all samples $Y^{(1,2)}_j$ for the first two stages.
    \item For each model $m_j$, observe the first two stages of samples from all other models and record them as its initial information set $Y'_j=Y^{(1,2)}_{-j}$.
    \item For each model $m_j$, use $Y'_j$ to process the observations and assign weights for the first two stages in logical order and then execute Stage~3 accordingly.
\end{enumerate}

Because different samples are mutually independent and the sampled questions in the first two stages are fixed in advance, this cold-start algorithm guarantees that both the selected questions and their weights are logically predetermined for every model. Naturally, this strategy also belongs to the unbiased sampling strategy class in Section~\ref{subsec:unbiased_estimation_class} and therefore remains unbiased. In essence, our cold-start algorithm is equivalent to $M$ warm-start instances in which each external model provides an average of $\frac{k_0}{n}+k_1$ observations per question.

\section{Experiments}

\subsection{Experimental Setup}

\subsubsection{Simulation Environment}
We test our algorithm against baselines in a realistic evaluation setting. To build the simulation environment, we fix a set of models and datasets and sample 200 trajectories per item to grade correctness, forming a reliable ground-truth distribution. For a model-item pair with $x$ passing trajectories, each query during testing independently returns a pass with probability $\frac{x}{200}$.

Because constructing this environment requires extensive sampling, we select 9 frontier models, mostly cost-effective sub-flagship and lightweight variants: GLM-5.3, GLM-5.3-Flash, DeepSeek-V4.1-Flash-1017, DeepSeek-V4-Flash-0731, Qwen3.7-Flash, Qwen3.8-Flash, MiniMax-M3.1-Flash, as well as Model A and Model B (anonymized due to compliance requirements). For datasets, we pick 8 single-turn public benchmarks (or representative subsets) that are not yet saturated for these models. They cover math competitions (problems 6 to 15 from each 2016-2025 AIME exam \citep{MAAAIME,PandoresAIME19832025}), code generation (BigCodeBench-Instruct\citep{zhuo2026bigcodebenchbenchmarkingcodegeneration} and LiveCodeBench\citep{jain2024livecodebenchholisticcontaminationfree}), complex reasoning (the Spatial Reasoning and Causal Understanding subsets of BBEH\citep{kazemi2025bigbenchextrahard}, and the Puzzle subset of KOR-Bench\citep{ma2025korbenchbenchmarkinglanguagemodels}), instruction following (IFBench\citep{pyatkin2025generalizingverifiableinstructionfollowing}), and non-STEM general knowledge (the Non-STEM subset of MMLU-Pro\citep{wang2024mmluprorobustchallengingmultitask}). To keep pre-sampling costs manageable, we draw at most 200 items from each dataset, yielding 1,563 items in total (175 to 200 per dataset). Detailed item counts, model pass rates, and per-item variances are listed in Appendix Table~\ref{tab:dataset_pass_rates} and \ref{tab:dataset_item_variances}. Appendix~\ref{subsec:model_benchmarks_details} also provides the exact item lists and access details for the raw evaluation data used to construct our evaluation environment. Note that our algorithm only uses binary pass/fail outcomes from each rollout, so its statistical structure does not depend on the number of interaction turns. Running 200 rollouts per item on expensive multi-turn benchmarks is impractical, making these lower-cost single-turn datasets a natural testbed.

We randomly split 4 models and 3 datasets into a training set for hyperparameter tuning, and hold out the rest as the test set (see Appendix~\ref{subsec:model_benchmarks_details} for the exact split). All evaluations follow a leave-one-out protocol. During training, we evaluate each training model using only the other training models as known models. During testing, we evaluate each test model using all remaining models as known models.

\subsubsection{Baselines, Evaluation Protocol and Metrics}
Within the Neyman allocation family, we compare against best-tuned 2-stage Neyman Allocation and best-tuned HBN\citep{shen2026speculativeevaluationstochasticllms,Hahn01012011}, along with TS-Neyman as a dynamic allocation baseline\citep{morikawa2026tsneymanposteriorsamplingadaptive}. Implementation details for 2-stage Neyman Allocation and the hyperparameter search spaces for all methods are provided in Appendix~\ref{subsubsec:baseline_implementations} and \ref{subsec:hyperparameter}. In every experiment, each stratum corresponds to a single item. We also include uniform sampling (Uniform) and oracle Neyman allocation (Oracle) as reference points.

We evaluate budgets of $b=8, 16, 32, 64, 128$. For all methods except TS-Neyman, we compute the variance (equal to the MSE) using \eqref{eq:optimize_object} and repeat each experiment 256 times to reduce experimental variance. For TS-Neyman, we compute the average MSE directly and repeat each experiment 2,048 times due to the larger experimental variance.

Since uniform sampling is the standard evaluation practice, we report MSE relative to Uniform. Specifically, we rescale the MSE of all methods by the same factor so that Uniform has an MSE of 1. To aggregate results across models and datasets, we normalize each model-dataset pair against Uniform first and then take the average. Note that TS-Neyman produces a biased estimate of the mean pass rate (see Appendix~\ref{subsubsec:ts_neyman_is_biased}). We report total MSE for all methods without separating bias from variance.

\subsubsection{Hyperparameter Selection}
\label{subsubsec:hyper_selection}
For all baselines, we tune hyperparameters (such as the stage-1 sample count and stage weights) directly on the test set so that we do not underestimate their performance.

In contrast, our method MMNA is tuned strictly on the training set via grid search using the leave-one-out procedure described above. The resulting recommended hyperparameters are listed in Appendix~\ref{subsec:hyperparameter} and generalize well to the test set below.

\subsection{Results}

Because the standard errors are small and barely affect the results, we report only the mean values in the main tables. Tables with standard errors are provided in Appendix~\ref{app:supp_results}.

\subsubsection{Main Results}
Table~\ref{tab:main_result} reports the average normalized MSE across all test models and datasets for each budget $b$. For $b=8$, we also provide results broken down by model and by dataset in Appendix~\ref{app:supp_results}.

\begin{table}[htbp]
\caption{Normalized MSE comparison across different evaluation budgets $b$. Best results (excluding Oracle) are in \textbf{bold}.}
\label{tab:main_result}
\centering\begin{small}\setlength{\tabcolsep}{5.5pt}\begin{tabular}{lccccc}
\toprule
\multirow{2}{*}{Method} & \multicolumn{5}{c}{Evaluation budget $b$} \\
\cmidrule(lr){2-6}
 & 8 & 16 & 32 & 64 & 128 \\
\midrule
Uniform        & \multicolumn{5}{c}{1.000} \\
Oracle         & 0.565 & 0.554 & 0.549 & 0.546 & 0.545 \\
\midrule
HBN            & 0.924 & 0.868 & 0.810 & 0.758 & 0.713\\
2-stage Neyman & 0.960 & 0.946 & 0.940 & 0.934 & 0.925 \\
TS-Neyman      & 1.025 & 0.984 & 0.915 & 0.840 & 0.762 \\
MMNA (ours)    & \textbf{0.790} & \textbf{0.751} & \textbf{0.711} & \textbf{0.682} & \textbf{0.658} \\
\bottomrule
\end{tabular}\end{small}
\end{table}

Our method MMNA reduces MSE by more than $7\%$ compared to the strongest baseline (HBN) across all budgets, and by more than $10\%$ at smaller budgets. Compared to Uniform, it cuts MSE by over $20\%$ at $b=8$, with the gap widening as $b$ increases. In terms of sample efficiency, MMNA at $b=8$ already outperforms 2-stage Neyman Allocation at $b=128$, and converges about 4 times faster than HBN. TS-Neyman suffers from bias at small $b$ and only becomes competitive at larger budgets, making it poorly suited for typical LLM evaluations where $b$ is small.

These gains come from using the IRT prior and historical model data to estimate item variances accurately even under tight budgets, whereas standard Neyman methods spend a large share of samples just estimating variance. As $b$ grows, our method also approaches the Oracle lower bound faster.

\subsubsection{Token Cost Efficiency}
We also measure the token consumption needed by each method to reach the same target MSE. The per-sample cost of each item is taken as its average token length over the pre-sampled trajectories, and the target MSE is set to that of Uniform at $b=10, 25, 100$. Because input-to-output pricing ratios vary widely for self-hosted models, we also report 1:5 input-to-output weighted token costs in Appendix~\ref{app:supp_results}, choosing this extreme ratio so that weighting effects are not underestimated.

\begin{table}[htbp]
\caption{Token cost (expressed in equivalent uniform budget) required to reach the same MSE as Uniform at $b \in \{10, 25, 100\}$. Best results (excluding Oracle) are in \textbf{bold}.}
\label{tab:token_cost}
\centering\begin{small}\setlength{\tabcolsep}{5.5pt}\begin{tabular}{lccc}
\toprule
\multirow{2}{*}{Method} & \multicolumn{3}{c}{Target MSE (Uniform budget $b$)} \\
\cmidrule(lr){2-4}
 & 10 & 25 & 100 \\
\midrule
Uniform         & 10.00 & 25.00 & 100.00 \\
Oracle          & 6.09  & 14.71 & 57.81  \\
\midrule
HBN             & 9.36  & 21.57 & 77.86  \\
2-stage Neyman  & 9.78  & 24.18 & 95.46  \\
TS-Neyman       & 10.60 & 24.38 & 83.21  \\
MMNA (ours)     & \textbf{8.37} & \textbf{19.73} & \textbf{74.40} \\
\bottomrule
\end{tabular}\end{small}
\end{table}

As shown in Table~\ref{tab:token_cost}, MMNA uses $16\%\sim26\%$ fewer tokens than Uniform and $4\%\sim11\%$ fewer than HBN. The 1:5 weighted results follow the same trend, showing that our method lowers real evaluation costs even when accounting for per-item token length differences and input-output cost weighting.

\subsubsection{Cold-Start Evaluation}
In the cold-start setting, we keep the same IRT parameters and only retune $k_1$ on the training set (recorded in Appendix~\ref{subsec:hyperparameter}). We evaluate all 9 models simultaneously on the test datasets, keeping all other settings identical to the main experiment.

\begin{table}[htbp]
\caption{Normalized MSE comparison under the cold-start setting across different evaluation budgets $b$. Best results (excluding Oracle) are in \textbf{bold}.}
\label{tab:cold_start}
\centering\begin{small}\setlength{\tabcolsep}{5.5pt}\begin{tabular}{lccccc}
\toprule
\multirow{2}{*}{Method} & \multicolumn{5}{c}{Evaluation budget $b$} \\
\cmidrule(lr){2-6}
 & 8 & 16 & 32 & 64 & 128 \\
\midrule
Uniform        & \multicolumn{5}{c}{1.000} \\
Oracle         & 0.561 & 0.550 & 0.545 & 0.542 & 0.541 \\
\midrule
HBN            & 0.925 & 0.870 & 0.813 & 0.760 & 0.715 \\
2-stage Neyman & 0.964 & 0.950 & 0.944 & 0.939 & 0.931 \\
TS-Neyman      & 1.023 & 1.002 & 0.941 & 0.861 & 0.785 \\
MMNA (ours)    & \textbf{0.798} & \textbf{0.754} & \textbf{0.715} & \textbf{0.682} & \textbf{0.652} \\
\bottomrule
\end{tabular}\end{small}
\end{table}

Table~\ref{tab:cold_start} shows that cold-start performance is close to the setting with historical data. At the tight budget of $b=8$, MMNA still cuts MSE by about $20\%$ over Uniform and $13\%$ over HBN. This shows that our approach does not strictly depend on historical logs. When evaluating multiple models together on a brand-new benchmark, it can still estimate model abilities and item difficulties on the fly to allocate samples efficiently.

\subsection{Ablation Studies}
We first ablate the stages of our three-stage design in Table~\ref{tab:ablation_result}. We remove Stage 1 and Stage 2 separately (removing Stage 3 reduces the algorithm to uniform sampling, so we omit it). Dropping Stage 1 degrades performance by $2\sim4$ percentage points, and dropping Stage 2 leads to an even larger drop. This confirms that the variance estimates passed from earlier stages are essential for later allocation.

\begin{table}[htbp]
\caption{Ablation study of the three-stage design across different evaluation budgets $b$ (normalized MSE). Best results are in \textbf{bold}.}
\label{tab:ablation_result}
\centering\begin{small}\setlength{\tabcolsep}{5.5pt}
\begin{tabular}{lccccc}
\toprule
\multirow{2}{*}{Variant} & \multicolumn{5}{c}{Evaluation budget $b$} \\
\cmidrule(lr){2-6}
 & 8 & 16 & 32 & 64 & 128 \\
\midrule
W/o stage 1     & 0.808 & 0.783 & 0.747 & 0.711 & 0.690 \\
W/o stage 2     & 0.828 & 0.820 & 0.821 & 0.827 & 0.838 \\
All 3 stages    & \textbf{0.790} & \textbf{0.751} & \textbf{0.711} & \textbf{0.682} & \textbf{0.658} \\
\bottomrule
\end{tabular} \end{small}
\end{table}

We next examine the effect of using MAP estimation instead of numerical integration, reported in Table~\ref{tab:ablation_MAP}. Specifically, we compare MAP against $(d+1)$-dimensional integration over the target model parameters $\theta_m$ and $\eta_m$ as an approximation to integrating over the full parameter space. We compute this $(d+1)$-dimensional integral via importance sampling, drawing 2,048 samples from a Student-$t$ proposal distribution and taking a weighted average of the variance estimates at these points. The results show that MAP avoids the overhead of numerical integration with almost no loss in accuracy compared to this $(d+1)$-dimensional integral. Since the remaining IRT parameters have a smaller effect on response probabilities, we expect MAP to remain close to full high-dimensional integration as well.

\begin{table}[htbp]
\caption{Normalized MSE comparison between MAP estimation and numerical integration over $\eta_m$ and $(\theta_m, \eta_m)$ across different evaluation budgets $b$. "Int." denotes numerical integration.}
\label{tab:ablation_MAP}
\centering\begin{small}\setlength{\tabcolsep}{4.5pt}\begin{tabular}{lccccc}
\toprule
\multirow{2}{*}{Method} & \multicolumn{5}{c}{Evaluation budget $b$} \\
\cmidrule(lr){2-6}
 & 8 & 16 & 32 & 64 & 128 \\
\midrule
MAP                        & 0.7902 & 0.7507 & 0.7105 & 0.6815 & 0.6579 \\
Int. on $\eta_m$           & 0.7895 & 0.7502 & 0.7102 & 0.6813 & 0.6578 \\
Int. on $\theta_m,\eta_m$  & 0.7888 & 0.7495 & 0.7096 & 0.6808 & 0.6576 \\
\bottomrule
\end{tabular}\end{small}
\end{table}

\section{Conclusion}

In this paper, we address variance reduction in LLM evaluation by constructing a class of strictly unbiased adaptive sampling and estimation strategies based on predictable weighting. Unbiasedness is guaranteed solely by the structure of this strategy class and does not rely on whether the prior modeling assumptions hold. Within this class, we propose Multi-Model Neyman Allocation (MMNA), which pairs a multidimensional IRT model that dynamically estimates per-item response variances with a three-stage Neyman allocation algorithm. We also extend this approach naturally to the cold-start setting where multiple models are evaluated simultaneously without historical logs. Experiments across multiple frontier models and public benchmarks show that MMNA reduces MSE by $21\%$ relative to uniform sampling and by over $14\%$ relative to the strongest baseline under a tight budget of $8$ samples per item on average. Further evaluations confirm that MMNA effectively lowers the token cost required to reach the same variance and retains most of its gains in the cold-start setting without historical records.

In addition, MMNA runs quickly on a CPU and introduces only a single synchronization barrier before the third stage, keeping the runtime overhead from CPU computation and limited parallelism minimal. We have packaged this method as a Python library for practical use. Details on usage and the variance estimates returned by the toolkit are provided in Appendix~\ref{sec:toolkit}. More broadly, combining auxiliary variance prediction with predictable early-stage weighting also offers a practical approach to general small-sample Neyman allocation beyond LLM evaluation.

\subsection{Limitations and Future Work}

Overall, our method still has two limitations that warrant further investigation:

\begin{itemize}
    \item \textbf{Room to improve the three-stage allocation strategy.} Even within our unbiased strategy class, fixing the sample counts in the first two stages limits the performance of the algorithm to some extent. Future work could introduce stronger planning strategies such as Monte Carlo tree search (MCTS) to explore other points on the Pareto frontier between algorithmic overhead (such as planning computation and synchronization cost) and estimation variance.
    \item \textbf{Extension to non-binary evaluation outcomes.} The current IRT model targets binary pass-rate evaluation and relies heavily on the direct link between the mean and variance of binary outcomes. When evaluation metrics take continuous scores or other non-binary outcomes where the variance cannot be derived directly from the mean, both IRT modeling and variance estimation become more difficult. This restricts the applicability of our method. We provide a preliminary discussion in Appendix~\ref{sec:non_binary} on adapting IRT to non-binary outcomes and why its performance is limited.
\end{itemize}

%
%
%
%
%

\bibliographystyle{preprint}
\bibliography{ref}

\clearpage
\appendix
\section{Pseudocode of MMNA Algorithm}

We attached the pseudocode of MMNA in Algorithm~\ref{alg:three_stage_neyman_irt}.

\begin{algorithm}[t]
\caption{MMNA: Three-Stage Neyman Allocation with an IRT Prior}
\label{alg:three_stage_neyman_irt}
\begin{algorithmic}[1]
\REQUIRE Target model $m$, questions $\{q_i\}_{i=1}^{n}$, historical observations $Y'$, budget $s=bn$, stage parameters $k_0,k_1$, and prior hyperparameters
\ENSURE An unbiased estimate $\widehat\mu$ of the target model's average accuracy

\STATE $\mathcal H\gets Y'$, $\widehat\mu\gets0$
\STATE $w_i\gets1$ for all $i=1,\dots,n$

\item[] \textbf{Stage 1:}
\STATE Select $S\subseteq\{1,\dots,n\}$ uniformly without replacement, with $|S|=k_0$
\FOR{each $i\in S$}
    \STATE Obtain a fresh response $Y_i$ from $(m,q_i)$
    \STATE $\widehat\mu\gets\widehat\mu+Y_i(bn)^{-1}$
    \STATE $w_i\gets w_i-b^{-1}$
\ENDFOR
\STATE Add the Stage 1 observations to $\mathcal H$

\item[] \textbf{Stage 2:}
\FOR{$j=0,\dots,k_1-1$}
    \STATE Compute $z_i$ by Equation~\eqref{eq:estimate_std} with conditions $\mathcal H$ for all $i$
    \STATE Compute $(c_i)_{i=1}^{n}$ using Equation~\eqref{eq:budget_allocation} with remaining budget $s-k_0-jn$, minimum allocation $k_1-j+1$, weights $w_i$, and quantities $z_i$
    \STATE Set $a_i\gets w_i/c_i$ for all $i$
    \STATE Obtain one fresh response $Y_i$ from each $(m,q_i)$
    \STATE $\widehat\mu\gets\widehat\mu+ \frac{1}{n}\sum_{i=1}^{n}a_iY_i$
    \STATE $w_i\gets w_i-a_i$ for all $i$
    \STATE Add the current round's observations to $\mathcal H$
\ENDFOR

\item[] \textbf{Stage 3:}
\STATE Compute $z_i$ by Equation~\eqref{eq:estimate_std} with conditions $\mathcal H$ for all $i$
\STATE Compute $(c_i)_{i=1}^{n}$ using Equation~\eqref{eq:budget_allocation} with remaining budget $s-k_0-k_1n$, minimum allocation $1$, weights $w_i$, and quantities $z_i$
\STATE Set $a_i\gets w_i/c_i$ for all $i$
\STATE Obtain $c_i$ fresh responses $Y_{i,1},\dots,Y_{i,c_i}$ from $(m,q_i)$ for all $i$
\STATE $\widehat\mu\gets\widehat\mu+\sum_{i=1}^n\frac{a_i}{n}\sum_{\ell=1}^{c_i}Y_{i,\ell}$
\STATE \textbf{return} $\widehat\mu$
\end{algorithmic}
\end{algorithm}

\clearpage

\section{Theorems on Convergence}
\label{sec:theorem}

Here we present the complete statement and proof of the convergence rate. For convenience of exposition, we do not distinguish between models/questions and their representations in what follows.

\begin{proposition}
    Suppose the representations of questions and models are discrete with finite Shannon entropy, i.e., $a=H(m)<\infty$ and $c=H(q)<\infty$, and satisfy $\E_{m,q} p(m,q)(1-p(m,q))>0$. Let $V_\star(v)$ denote the expected variance of the integer oracle with total budget $nb$ and at least $k_1+1$ samples per question, and let $V_A=\E(\widehat\mu-\mu)^2$ denote the variance of our three-stage Neyman sampling scheme. Then:
    $$
    G:=\frac{V_A}{V_\star}-1=O\ab(n^{-1/3}+(M+1)^{-1/2})
    $$
\end{proposition}

This result shows that our method overcomes the limitation of fixed weights in two-stage Neyman allocation and can approach the integer Neyman allocation with a per-question lower bound on sample counts when the numbers of questions and models are large.

\renewcommand{\H}{\mathcal H}
\newcommand{\I}{\mathcal I}
\begin{proof}

    Let $v_i=p_i(1-p_i)$ denote the variance of each question. Let $\H_j$ be the information set after $j$ rounds of Stage~2 sampling, and define:

    $$
    \begin{aligned}
        \I_{j,i}=&\E \KL{\bern(p_i)}{\bern(\E(p_i\mid\H_j))}\\
        \I_j=&\dfrac 1n\sum_i \I_{j,i}
    \end{aligned}
    $$

    For a set of $s$ observations $Y_1,\dots,Y_s$ that are pairwise symmetric and conditionally independent given the latent state $\Theta$, the conditional mutual information between any single observation (say $Y_e$) and $\Theta$ satisfies:

    $$
    I(\Theta;Y_e\mid Y_{-e})=\frac 1s \sum_{e'} I(\Theta;Y_{e'}\mid Y_{-e'})\le \frac 1sI(\Theta;Y)\le \frac 1sH(\Theta)
    $$

    When predicting one of the observations $Y_e$, the expected KL divergence is equivalent to the conditional mutual information:

    $$
    \begin{aligned}
        I(\Theta;Y_e\mid Y_{-e})
        &=\E\log\frac{P(Y_e\mid\Theta,Y_{-e})}{P(Y_e\mid Y_{-e})}\\
        &=\E_{\Theta,Y_{-e}}\ab(\sum_yP(y\mid\Theta,Y_{-e})\log\frac{P(y\mid\Theta,Y_{-e})}{P(y\mid Y_{-e})})\\
        &=\E_{\Theta,Y_{-e}}\KL{P(Y_e\mid\Theta,Y_{-e})}{P(Y_e\mid Y_{-e})}
    \end{aligned}
    $$

    Naturally, this also implies that if we select a subset of observations from a larger information set that forms a pairwise symmetric observation set, the predictive KL divergence can likewise be bounded.

    Accordingly, for $\H_0$, we select an $(M+1)\times k_0$ matrix in which one entry is the position to be estimated and all other entries have already been observed; specifically, this matrix can be formed by $k_0-1$ questions observed in Stage~1 together with the target question, across all $M+1$ models. Thus:

    $$
    \I_0\le \frac{H(m_{\text{matrix}},q_{\text{matrix}})}{(M+1)k_0}=\dfrac a{k_0}+\dfrac c{M+1}
    $$

    Similarly, for $\H_j$, we select an $(M+1)\times n\times j$ tensor consisting of all models, all questions, and $j$ observations for each pair, leaving one entry of the target model--question pair for the prediction target. We obtain:

    $$
    \I_j\le \frac 1j\ab(\frac an+\frac c{M+1})
    $$

    Let $\overline p_i^j=\E\ab(p_i\mid\H_j)$ and $u_i^j=\E\ab(v_i\mid\H_j)$. Since $p(1-p)$ is $1$-Lipschitz, Pinsker's inequality gives:

    $$
    \E \ab|v_i-u_i^j|\le 2\E\ab|p_i-\overline p_i^j|\le \sqrt{2\I_{j,i}}
    $$

    By Jensen's inequality:

    $$
    \frac 1n\sum_i\E \ab|v_i-u_i^j|\le \sqrt{2\I_{j}}
    $$
    Next, we convert the variance prediction error into allocation loss. Let $w_i^j$ denote the remaining weight after completing $j$ rounds of Stage~2, and define
    $$
    B_j=nb-k_0-nj,\qquad \ell_j=k_1-j+1,\qquad F_j(w;x)=\min_{\substack{\sum_iT_i=B_j\\T_i\in\mathbb N,\ T_i\ge\ell_j}}\sum_i\frac{w_i^2x_i}{T_i}
    $$
    Since $0\le w_i\le1$, any feasible plan satisfies the same error bound, and therefore
    $$
    \ab|F_j(w;x)-F_j(w;y)|\le\frac1{\ell_j}\sum_i\ab|x_i-y_i|
    $$

    For round $j+1$ of Stage~2, let $T^j$ be the optimal plan when $x=u^j$. The weights for this round and their updates are
    $$
    \alpha_i^j=\frac{w_i^j}{T_i^j}, \qquad w_i^{j+1}=w_i^j-\alpha_i^j
    $$
    We define the regret of this round as the degradation relative to the optimal policy incurred by executing this step:
    $$
    \rho_{2,j}=\sum_i v_i(\alpha_i^j)^2+F_{j+1}(w^{j+1};v)-F_j(w^j;v)
    $$
    Since $T^j-\mathbf1$ remains feasible in the next round, we have
    $$
    \begin{aligned}
    \rho_{2,j}&\le\sum_i\frac{(w_i^j)^2v_i}{T_i^j}-F_j(w^j;v),\\
    \E\rho_{2,j}&\le\E\ab(F_j(w^j;u^j)-F_j(w^j;v))\\
    &\le\frac1{\ell_j}\sum_i\E\ab|v_i-u_i^j|\\
    &\le\frac{n\sqrt{2\I_j}}{k_1-j+1}
    \end{aligned}
    $$

    Similarly, we define the regret for Stage~3 as
    $$
    \rho_3=\sum_i\frac{(w_i^{k_1})^2v_i}{T_i^{k_1}}-F_{k_1}(w^{k_1};v)
    $$
    We have
    $$
    \E\rho_3=\E\ab(F_{k_1}(w^{k_1};u^{k_1})-F_{k_1}(w^{k_1};v))\le n\sqrt{2\I_{k_1}}
    $$

    Since $w_i^0\le1$, we can upper-bound $F_0(w^0;v)$ by relaxing the remaining weights directly to $1$.
    Starting from the oracle plan, we sequentially remove $k_0$ calls. Before each removal, there must exist some question whose current count satisfies $T_i\ge b$.
    After removing one call from this question, it still satisfies $T_i-1\ge b-1\ge k_1+1$,
    while the risk increment is at most
    $$
    \frac{v_i}{T_i-1}-\frac{v_i}{T_i}=\frac{v_i}{T_i(T_i-1)}\le\frac1{4b(b-1)}.
    $$
    Adding the variance contribution from the Stage~1 responses themselves yields
    $$
    \rho_1\le\frac{k_0}{4b^2}+\frac{k_0}{4b(b-1)}\le\frac{k_0}{b^2}
    $$

    All weights are determined before the corresponding responses are observed, and the weights for each question sum to one;
    therefore, the estimation error is a sum of martingale differences, and its risk equals the expectation of the sum of weighted variances across all responses.
    Telescoping the continuation values gives
    $$
    n^2(V_A-V_\star)
    =\E\rho_1+\sum_{j=0}^{k_1-1}\E\rho_{2,j}+\E\rho_3
    $$
    On the other hand, let $\kappa_\star=\E_m(\E_q\sqrt{v(m,q)})^2$. Since $\overline v=\E_{m,q} v(m,q)>0$, we have:
    $$
    \kappa_\star=\E_m\ab(\E_q\sqrt{v(m,q)})^2\ge 4\E_m\ab(\E_q v)^2\ge 4 \overline v^2>0
    $$
    By the Cauchy--Schwarz inequality:
    $$
    \begin{aligned}
    V_\star
    &\ge\frac1{n^2}\E_{m,q}\ab(\min_{\sum_iN_i=nb,N_i>0}\sum_i\frac{v_i}{N_i})\\
    &\ge\frac1{nb}\E_{m,q}\left(\frac1n\sum_i\sqrt{v_i}\right)^2\\
    &\ge\frac1{nb}\E_m\left(\E_q\sqrt{p(m,q)(1-p(m,q))}\right)^2=\frac{\kappa_\star}{nb}
    \end{aligned}
    $$
    Fixing $b$ and $k_1$ and absorbing constants, we obtain
    $$
    \begin{aligned}
    G:=\frac{V_A}{V_\star}-1
    &\le C\ab(\frac{k_0}{n}+\sum_{j=0}^{k_1}\frac{\sqrt{\I_j}}{k_1-j+1})\\
    &\le C\ab(\frac{k_0}{n}+\sqrt{\frac a{k_0}+\frac c{M+1}}+\sum_{j=1}^{k_1}\sqrt{\frac1j\left(\frac an+\frac c{M+1}\right)})
    \end{aligned}
    $$
    Setting $k_0=\lfloor n^{2/3}\rfloor$, we have:
    $$
    G=O\left(n^{-1/3}+(M+1)^{-1/2}\right)
    $$
\end{proof}

Furthermore, suppose the representations of $m$ and $q$ are continuous, but there exist constants $A_m,A_q,L<\infty$ such that for any $\delta_m,\delta_q\in(0,1]$, there exist discrete quantized representations $Z_m=Q_{\delta_m}(m)$ and $Z_q=Q_{\delta_q}(q)$, with $p_Z=\E\ab(p\mid Z_m,Z_q)$. Assume that the information required for quantization grows at most logarithmically:
$$
H(Z_m)\le A_m\log\frac e{\delta_m},
\qquad
H(Z_q)\le A_q\log\frac e{\delta_q}
$$
and that the predictive approximation error satisfies
$$
\varepsilon_{\delta_m,\delta_q}:=\E\KL{\bern(p)}{\bern(p_Z)}\le L(\delta_m^2+\delta_q^2)
$$

Let $a_{\delta_m}=H(Z_m)$ and $c_{\delta_q}=H(Z_q)$. For any group of observations $Y=(Y_1,\dots,Y_s)$, let $\Theta$ be the latent state generating these observations and $Z$ be the corresponding quantized representation. Since $Z$ is a function of $\Theta$ and the observations are conditionally independent given $\Theta$, we have
$$
\begin{aligned}
I(\Theta;Y)
&=I(Z;Y)+I(\Theta;Y\mid Z)\\
&\le H(Z)+\sum_{e=1}^s I(\Theta;Y_e\mid Z)\\
&= H(Z)+s\varepsilon_{\delta_m,\delta_q}
\end{aligned}
$$
Therefore, compared with the case where the representations themselves are discrete, we simply replace $a$ and $c$ with $a_{\delta_m}$ and $c_{\delta_q}$ and add $\varepsilon_{\delta_m,\delta_q}$, yielding the information bounds under discretization of continuous representations:
$$
\begin{aligned}
\I_0&\le\frac{a_{\delta_m}}{k_0}+\frac{c_{\delta_q}}{M+1}+\varepsilon_{\delta_m,\delta_q}\\
\I_j&\le\frac{a_{\delta_m}}{nj}+\frac{c_{\delta_q}}{(M+1)j}+\varepsilon_{\delta_m,\delta_q}
\end{aligned}
$$
Choosing $\delta_m=k_0^{-1/2}$ and $\delta_q=(M+1)^{-1/2}$ for $\I_0$, and $\delta_m=(nj)^{-1/2}$ and $\delta_q=((M+1)j)^{-1/2}$ for $\I_j$, we have:
$$
\begin{aligned}
\I_0&\le(A_m+L)\frac{\log(ek_0)}{k_0}+(A_q+L)\frac{\log(e(M+1))}{M+1}\\
\I_j&\le(A_m+L)\frac{\log(enj)}{nj}+(A_q+L)\frac{\log(e(M+1)j)}{(M+1)j}
\end{aligned}
$$
Consequently,
$$
G=O\left(n^{-1/3}\sqrt{\log(en)}+\sqrt{\frac{\log(e(M+1))}{M+1}}\right)
$$

We can verify that if the representation parameters of models and questions in the IRT model are discretized component-wise using the operator $\operatorname{disc}_\delta(x)=\delta\operatorname{round}\ab(\frac x\delta)$, then they satisfy both the information and error conditions above:

For any Gaussian coordinate $X$, let $K=\operatorname{round}(X/\delta)$.
Since the rounding error is at most $1/2$, $\var(K)\le2\var(X)/\delta^2+1/2$.
By the entropy--variance bound for integer-valued random variables,
$$
H(\operatorname{disc}_\delta(X))=H(K)\le\frac12\log\ab(2\pi e\ab(\var(K)+\frac1{12}))\le C_X+\log(e/\delta)
$$
Summing over all coordinates yields $H(Z_m)\le A_m\log(e/\delta_m)$ and $H(Z_q)\le A_q\log(e/\delta_q)$.

Let $u$ denote the IRT logit and $u_\delta$ denote the logit evaluated at the quantized parameters. Since the quantization error of each coordinate is at most half of the corresponding step size, expanding the bilinear term in the logit and using the finite second moments of the Gaussian parameters gives
$$
\E(u-u_\delta)^2\le C(\delta_m^2+\delta_q^2)
$$
Hence:
$$
\begin{aligned}
\E\KL{\bern(p)}{\bern(p_Z)}&\le\E\KL{\bern(\sigma(u))}{\bern(\sigma(u_\delta))}\\
&\le\frac18\E(u-u_\delta)^2\le L(\delta_m^2+\delta_q^2)
\end{aligned}
$$

\clearpage
\section{Experimental Details}

\subsection{Models and Benchmarks}
\label{subsec:model_benchmarks_details}

%

We assign GLM-5.3-Flash, DeepSeek-V4.1-Flash-1017, DeepSeek-V4-Flash-0731, and Qwen3.8-Flash to the training split. The remaining models form the test split. Similarly, we assign MMLU-Pro (Non-STEM), LiveCodeBench and AIME to the training split. The remaining datasets form the test split. MMLU-Pro (Non-STEM) includes the 7 subject categories of law, business, economics, other, psychology, history, and philosophy.

We specify exact checkpoint versions for the DeepSeek models and use API calls from November 2026 for all other models without checkpoint identifiers (with Model A and Model B anonymized due to compliance requirements). We release our reproduction code and raw evaluation data in the \texttt{main} branch of our public repository (\url{https://github.com/THU-Agent/efficient-agent-eval-pub}). Specifically, \texttt{data/aggr.csv} provides the pass rate of each item-model pair in the format \texttt{pass/total} with $\text{total}=200$, along with the exact subset of item IDs used for each dataset. Tables~\ref{tab:dataset_pass_rates} and~\ref{tab:dataset_item_variances} summarize the item count of each dataset along with each model's mean pass rate and mean per-item response variance across datasets, where the mean response variance is defined as $\frac{1}{n}\sum_{i=1}^{n} p_i(1-p_i)$.

\subsection{Baseline Implementations and Comments}

\subsubsection{Implementations}
\label{subsubsec:baseline_implementations}

%

For HBN \citep{shen2026speculativeevaluationstochasticllms} and TS-Neyman \citep{morikawa2026tsneymanposteriorsamplingadaptive}, we follow the implementations described in their respective papers and use the asynchronous HBN-async variant for HBN. For two-stage Neyman allocation with a given first-stage sample size $k$ and combination weight $\omega$, we implement the following procedure:

\begin{enumerate}
    \item Sample each item $q_i$ a total of $k$ times to obtain outcomes $Y^{(1)}_{i,j}$ for $j\in\{1,\dots,k\}$. Compute $\widehat\mu_i=\frac{1}{k}\sum_{j=1}^{k}Y^{(1)}_{i,j}$, $\widehat\sigma_i=\sqrt{\widehat\mu_i(1-\widehat\mu_i)}$, and $\widehat\mu^{(1)}=\frac{1}{n}\sum_{i=1}^{n}\widehat\mu_i$.
    \item Allocate the remaining budget $s-kn$ across items in proportion to $\widehat\sigma_i$ as integers subject to $c_i\ge 1$, and denote the resulting sample counts by $c_i$.
    \item Sample each item $q_i$ a total of $c_i$ times to obtain outcomes $Y^{(2)}_{i,j}$ for $j\in\{1,\dots,c_i\}$, and compute $\widehat\mu^{(2)}=\frac{1}{n}\sum_{i=1}^{n}\frac{1}{c_i}\sum_{j=1}^{c_i}Y^{(2)}_{i,j}$.
    \item Compute the final estimate $\widehat\mu=\omega\widehat\mu^{(1)}+(1-\omega)\widehat\mu^{(2)}$.
\end{enumerate}

\subsubsection{Two-Stage Neyman Allocation and Its Variants as Unbiased Policies}
\label{subsubsec:2stage_neyman_representation}

%
%
%

Following Section~\ref{subsubsec:baseline_implementations}, we define variants of this class of methods by replacing $c_i$ with any other sample allocation derived from $Y^{(1)}$. Then $\omega$ is $\F_0$-measurable, $c_i$ is $\sigma\ab(\F_0,Y^{(1)})$-measurable, and $\sigma(\F_0,c_1,\dots,c_n)\subseteq \sigma\ab(\F_0,Y^{(1)})$. The procedure can be rewritten as follows:

\begin{itemize}
    \item For $t\in\{1,\dots,kn\}$, set $I_t=t\bmod n+1$ and $a_t=\frac{\omega}{k}$. Both $I_t$ and $a_t$ are $\F_0$-measurable with $\F_0\subseteq \F_{t-1}$.
    \item For $t\in\{kn+1,\dots,s\}$, let $j=\min\{r\mid\sum_{\ell=1}^{r}c_\ell\ge t-kn\}$, and set $I_t=j$ and $a_t=\frac{1-\omega}{c_j}$. Both $I_t$ and $a_t$ are $\sigma(\F_0,c_1,\dots,c_n)$-measurable with $\sigma(\F_0,c_1,\dots,c_n)\subseteq\F_{kn}\subseteq\F_{t-1}$.
\end{itemize}

Moreover, it clearly holds that
$$
a_t\ge 0, \quad \sum_t [I_t=i] a_t=1.
$$

\subsubsection{Finite-Sample Bias of Adaptive Sample Pooling and an Example on TS-Neyman}
\label{subsubsec:ts_neyman_is_biased}

%
%
%
%
%
%

The dependence between sample counts and observed outcomes can introduce finite-sample bias when a method adaptively allocates its sampling budget based on past observations and forms the final estimate from the pooled sample mean of each item. We model such methods using the following policy class. Let $s$ denote the total sampling budget, and let $I_t$ and $Y_t$ denote the sampled item and outcome at step $t$ satisfying
$$
\E(Y_t\mid\mathcal F_{t-1},I_t)=p_{I_t}.
$$
Let $n_i=\sum_{t=1}^{s}[I_t=i]$ denote the final sample count for item $i$, and assume that initialization guarantees $n_i\ge 1$. Pooling all samples directly yields the estimator
$$
\widehat\mu=\frac{1}{n}\sum_{i=1}^{n}\frac{\sum_{t=1}^{s}[I_t=i]Y_t}{n_i}.
$$
Define the centered cumulative outcome
$$
M_i=\sum_{t=1}^{s}[I_t=i](Y_t-p_i).
$$
By the properties of conditional expectation, we have $\E(M_i)=0$. Because the random denominator $n_i$ depends on past observations, we obtain
$$
\E(\widehat\mu)-\mu=\frac{1}{n}\sum_{i=1}^{n}\E\ab(\frac{M_i}{n_i})=\frac{1}{n}\sum_{i=1}^{n}\cov\ab(M_i,\frac{1}{n_i}).
$$
The covariances above are not guaranteed to be zero in general, so this estimator does not have a general finite-sample unbiasedness guarantee. Consider the following example.

Suppose we sample $2$ items a total of $5$ times to estimate their mean pass rate, where both items have pass rate $p=\frac{1}{4}$. TS-Neyman samples each item twice first and then allocates the next sample as follows:
\begin{itemize}
    \item If the two items have the same sample variance, each item receives the next sample with probability $\frac{1}{2}$.
    \item Otherwise, the item with the larger sample variance receives the next sample with probability $q$.
\end{itemize}
Direct calculation yields
$$
\E\widehat\mu=\frac{1}{4}-\frac{2q-1}{64}.
$$
For example, setting the TS-Neyman prior parameters to $\nu_0=1$ and $s_0^2=\frac{1}{4}$ gives $q=\frac{3}{4}$ and $\E\widehat\mu-\mu=-\frac{1}{128}$. Other finite prior parameter choices also yield $q>\frac{1}{2}$ and make the algorithm biased.

Note that any similar algorithm that adaptively allocates samples based solely on sample variances with $q\not=\frac{1}{2}$ is also biased.

\subsection{Hyperparameter Search and Selected Configurations}
\label{subsec:hyperparameter}

Table~\ref{tab:hyperparam_search} lists the search ranges for the hyperparameters. Table~\ref{tab:recommended_hyperparams} reports the recommended IRT hyperparameters along with the recommended values of $k_0$ and $k_1$ across budgets for both warm-start and cold-start settings. Because the full search grid is large, we alternate between optimizing the IRT model and optimizing $k_0$ and $k_1$ in the warm-start setting. When updating the IRT hyperparameters, we search only within $2$ grid levels above and below their current values. In the cold-start setting, we optimize only $k_0$ and $k_1$.

\begin{figure}[t]
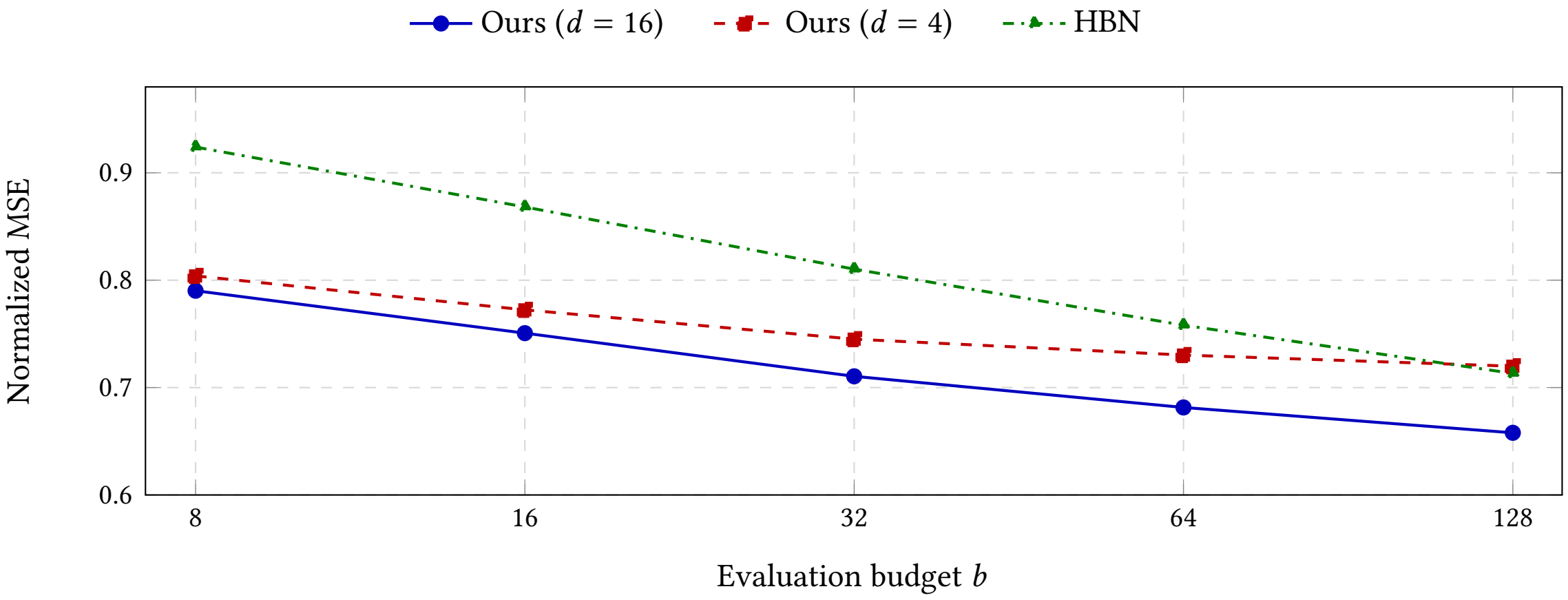

\centering
\begin{lineplots}[
    group style={group size=1 by 1},
    width=0.92\linewidth,
    height=5.5cm,
    xlabel={Evaluation budget $b$},
    xmode=log,
    log basis x=2,
    xmin=7.2, xmax=142,
    xtick={8,16,32,64,128},
    xticklabels={8,16,32,64,128},
    legend columns=3,
]
\nextgroupplot[
    ylabel={Normalized MSE},
    ymin=0.60, ymax=0.98,
    ytick={0.60,0.70,0.80,0.90},
    shared legend,
]
\addplot+ coordinates {(8,0.7902) (16,0.7507) (32,0.7105) (64,0.6815) (128,0.6579)};
\addlegendentry{Ours ($d=16$)}
\addplot+ coordinates {(8,0.8040) (16,0.7724) (32,0.7451) (64,0.7303) (128,0.7199)};
\addlegendentry{Ours ($d=4$)}
\addplot+ coordinates {(8,0.9240) (16,0.8682) (32,0.8103) (64,0.7581) (128,0.7132)};
\addlegendentry{HBN}
\end{lineplots}
\caption{Normalized MSE (Uniform $= 1$) across evaluation budgets $b$ for our method with $d=4$ and $d=16$ compared against HBN under the warm-start setting. The $d=4$ and $d=16$ configurations use their respective tuned loading scales ($s_\alpha=1/\sqrt{2}/\sqrt d$ and $s_\alpha=1/\sqrt d$).}
\label{fig:selected_dimension_budget}
\end{figure}

For the IRT degrees of freedom $d_{\text{IRT}}$, we recommend setting $d_{\text{IRT}} \ge M_{\text{total}} = M_{\text{history}} + M_{\text{eval}}$, where $M_{\text{total}} = M + 1$ in the warm-start setting and $M_{\text{total}} = M$ in the cold-start setting. Since the $M_{\text{total}} \times n$ logit matrix has rank at most $M_{\text{total}}$, choosing $d_{\text{IRT}} \ge M_{\text{total}}$ ensures that the model has enough capacity to represent the underlying pass-rate matrix. Otherwise, the model risks underfitting, and this issue becomes more pronounced as $b$ increases because larger budgets both allow and require more accurate pass-rate estimates. In our implementation, the model intercept contributes one degree of freedom so that $d_{\text{IRT}} = d + 1$, which means setting $d \ge M$ is recommended when using $M$ historical models to help estimate the variance of a target model. Figure~\ref{fig:selected_dimension_budget} shows how performance degrades as $b$ increases when $d$ is small (such as $d=4$ with $M=8$).

\begin{table}[t]
\caption{Mean pass rate of each model across all evaluation benchmarks, together with the number of items ($n$) per dataset.}
\label{tab:dataset_pass_rates}
\begin{center} \begin{small} \setlength{\tabcolsep}{4pt} \begin{tabular}{lcccccccc}
\toprule
 & MMLU-Pro & BigCodeBench- & LiveCode- & \multirow{2}{*}{AIME} & BBEH & KOR-Bench & BBEH & \multirow{2}{*}{IFBench} \\
 & (Non-STEM) & Instruct & Bench &  & (Causal) & (Puzzle) & (Spatial) &  \\
\#Items ($n$) & 200 & 200 & 175 & 188 & 200 & 200 & 200 & 200 \\
\midrule
Qwen3.7-Flash                & 0.786 & 0.478 & 0.585 & 0.352 & 0.554 & 0.412 & 0.484 & 0.328 \\
MiniMax-M3.1-Flash           & 0.737 & 0.489 & 0.518 & 0.462 & 0.371 & 0.509 & 0.772 & 0.507 \\
GLM-5.3                      & 0.717 & 0.431 & 0.429 & 0.534 & 0.329 & 0.519 & 0.371 & 0.465 \\
GLM-5.3-Flash                & 0.746 & 0.460 & 0.440 & 0.264 & 0.394 & 0.537 & 0.465 & 0.505 \\
DeepSeek-V4.1-Flash-1017     & 0.831 & 0.524 & 0.689 & 0.456 & 0.325 & 0.608 & 0.938 & 0.725 \\
DeepSeek-V4-Flash-0731       & 0.803 & 0.349 & 0.310 & 0.821 & 0.361 & 0.477 & 0.712 & 0.683 \\
Qwen3.8-Flash                & 0.806 & 0.482 & 0.647 & 0.358 & 0.538 & 0.435 & 0.747 & 0.399 \\
Model A                      & 0.756 & 0.476 & 0.706 & 0.784 & 0.391 & 0.467 & 0.673 & 0.530 \\
Model B                      & 0.778 & 0.488 & 0.819 & 0.756 & 0.385 & 0.511 & 0.714 & 0.528 \\
\bottomrule
\end{tabular} \end{small} \end{center}
\end{table}

\begin{table}[t]
\caption{Mean per-item response variance of each model across all evaluation benchmarks.}
\label{tab:dataset_item_variances}
\begin{center} \begin{small} \setlength{\tabcolsep}{4pt} \begin{tabular}{lcccccccc}
\toprule
 & MMLU-Pro & BigCodeBench- & LiveCode- & \multirow{2}{*}{AIME} & BBEH & KOR-Bench & BBEH & \multirow{2}{*}{IFBench} \\
 & (Non-STEM) & Instruct & Bench &  & (Causal) & (Puzzle) & (Spatial) &  \\
\midrule
Qwen3.7-Flash                & 0.041 & 0.050 & 0.076 & 0.085 & 0.054 & 0.067 & 0.124 & 0.076 \\
MiniMax-M3.1-Flash           & 0.052 & 0.069 & 0.067 & 0.077 & 0.078 & 0.070 & 0.130 & 0.101 \\
GLM-5.3                      & 0.074 & 0.059 & 0.033 & 0.112 & 0.087 & 0.047 & 0.078 & 0.062 \\
GLM-5.3-Flash                & 0.064 & 0.060 & 0.035 & 0.112 & 0.088 & 0.055 & 0.079 & 0.069 \\
DeepSeek-V4.1-Flash-1017     & 0.021 & 0.050 & 0.047 & 0.075 & 0.076 & 0.025 & 0.046 & 0.075 \\
DeepSeek-V4-Flash-0731       & 0.027 & 0.067 & 0.028 & 0.065 & 0.053 & 0.035 & 0.132 & 0.092 \\
Qwen3.8-Flash                & 0.043 & 0.049 & 0.088 & 0.079 & 0.069 & 0.077 & 0.141 & 0.093 \\
Model A                      & 0.051 & 0.042 & 0.103 & 0.105 & 0.073 & 0.065 & 0.135 & 0.098 \\
Model B                      & 0.046 & 0.045 & 0.058 & 0.087 & 0.064 & 0.071 & 0.110 & 0.104 \\
\bottomrule
\end{tabular} \end{small} \end{center}
\end{table}

\begin{table}[t]
\caption{Hyperparameter search ranges.}
\label{tab:hyperparam_search}
\begin{center} \begin{small} \setlength{\tabcolsep}{6pt} \begin{tabular}{lll}
\toprule
Component & Hyperparameter & Search Range \\
\midrule
\multirow{5}{*}{IRT Model}
 &  $d$ & $\{8,16,32\}$ \\
 &  $\sigma_\alpha$ & $[2^{-6},2^4]\cdot d^{-1/2}$ \\
 &  $\sigma_\beta$ & $[2^{-6},2^4]$ \\
 &  $\sigma_\theta$ & Fixed at $1$ \\
 &  $\sigma_\eta$ & $[2^{-6},2^4]$ \\
\midrule
\multirow{2}{*}{Three-Stage Allocation}
 & $k_0$ & $\{32,48,64,96,128\}$ \\
 & $k_1$ & $16$ log-spaced values in $\ab[\sqrt{b}, \frac{b}{2}]$ \\
\midrule
\multirow{2}{*}{2-stage Neyman and HBN}
 &  $k$ & $\{1,\dots,b-1\}$ \\
 & $\omega$ & $[0,1]$\\
\midrule
 TS-Neyman &  $(m_0, \nu_0, s_0^2)$ & Fixed at $(2, 2, 0.25)$ \\
\bottomrule
\end{tabular} \end{small} \end{center}
\end{table}

\begin{table}[t]
\caption{Recommended hyperparameters selected on the training split, including (a) IRT model hyperparameters and (b) recommended $(k_0, k_1)$ schedules across budgets $b$ for warm-start and cold-start evaluation.}
\label{tab:recommended_hyperparams}
\begin{center} \begin{small} \setlength{\tabcolsep}{6pt}

\textbf{(a) Recommended IRT hyperparameters}\\[4pt]
\begin{tabular}{lc}
\toprule
Hyperparameter & Recommended Value \\
\midrule
$d$ & $\max(16,M)$ \\
$\sigma_\alpha$ & $1\cdot d^{-1/2}$ \\
$\sigma_\beta$ & $4$ \\
$\sigma_\theta$ & $1$ \\
$\sigma_\eta$ & $1$ \\
\bottomrule
\end{tabular}

\vspace{10pt}

\textbf{(b) Recommended $(k_0, k_1)$ across budgets}\\[4pt]
\begin{tabular}{ccccc}
\toprule
\multirow{2}{*}{Budget $b$} & \multicolumn{2}{c}{Warm-Start} & \multicolumn{2}{c}{Cold-Start} \\
\cmidrule(lr){2-3} \cmidrule(lr){4-5}
 & $k_0$ & $k_1$ & $k_0$ & $k_1$ \\
\midrule
8   & 64  & 3  & 48  & 3 \\
16  & 64  & 7  & 48  & 7 \\
32  & 64  & 13 & 48  & 14 \\
64  & 64  & 26 & 48  & 26 \\
128 & 128 & 50 & 96  & 45 \\
\bottomrule
\end{tabular}

\end{small}
\end{center}
\end{table}

\section{Supplementary Experimental Results}
\label{app:supp_results}


This section presents supplementary experimental results. Tables~\ref{tab:main_result_se}, \ref{tab:token_cost_se}, \ref{tab:cold_start_se}, \ref{tab:ablation_result_se}, and~\ref{tab:ablation_MAP_se} provide versions of the five main-text tables with standard errors. Table~\ref{tab:token_cost_weighted} shows the equivalent uniform sampling budget required by each method to reach the same MSE as Uniform under 1:5 input-to-output token price weighting. Table~\ref{tab:breakdown_dataset} lists the normalized MSE at $b=8$ for each dataset averaged over the 5 test models, and Table~\ref{tab:breakdown_model} lists the normalized MSE at $b=8$ for each model averaged over the 5 test datasets.

\begin{table}[t]
\caption{Normalized MSE comparison across different evaluation budgets $b$ (with standard error). Best results (excluding Oracle) are in \textbf{bold}.}
\label{tab:main_result_se}
\begin{center}\begin{small}\setlength{\tabcolsep}{5.5pt}\begin{tabular}{lccccc}
\toprule
\multirow{2}{*}{Method} & \multicolumn{5}{c}{Evaluation budget $b$} \\
\cmidrule(lr){2-6}
 & 8 & 16 & 32 & 64 & 128 \\
\midrule
Uniform        & \multicolumn{5}{c}{$1.000\,{\scriptstyle\pm 0.000}$} \\
Oracle         & $0.565\,{\scriptstyle\pm 0.000}$ & $0.554\,{\scriptstyle\pm 0.000}$ & $0.549\,{\scriptstyle\pm 0.000}$ & $0.546\,{\scriptstyle\pm 0.000}$ & $0.545\,{\scriptstyle\pm 0.000}$ \\
\midrule
HBN            & $0.924\,{\scriptstyle\pm 0.000}$ & $0.868\,{\scriptstyle\pm 0.000}$ & $0.810\,{\scriptstyle\pm 0.000}$ & $0.758\,{\scriptstyle\pm 0.000}$ & $0.713\,{\scriptstyle\pm 0.000}$\\
2-stage Neyman & $0.960\,{\scriptstyle\pm 0.000}$ & $0.946\,{\scriptstyle\pm 0.000}$ & $0.940\,{\scriptstyle\pm 0.000}$ & $0.934\,{\scriptstyle\pm 0.000}$ & $0.925\,{\scriptstyle\pm 0.000}$ \\
TS-Neyman      & $1.025\,{\scriptstyle\pm 0.006}$ & $0.984\,{\scriptstyle\pm 0.006}$ & $0.915\,{\scriptstyle\pm 0.005}$ & $0.840\,{\scriptstyle\pm 0.005}$ & $0.762\,{\scriptstyle\pm 0.005}$ \\
MMNA (ours)    & $\mathbf{0.790}\,{\scriptstyle\pm 0.000}$ & $\mathbf{0.751}\,{\scriptstyle\pm 0.000}$ & $\mathbf{0.711}\,{\scriptstyle\pm 0.000}$ & $\mathbf{0.682}\,{\scriptstyle\pm 0.000}$ & $\mathbf{0.658}\,{\scriptstyle\pm 0.000}$ \\
\bottomrule
\end{tabular}\end{small}\end{center}
\end{table}

\begin{table}[t]
\caption{Token cost (expressed in equivalent uniform budget) required to reach the same MSE as Uniform at $b \in \{10, 25, 100\}$ (with standard error). Best results (excluding Oracle) are in \textbf{bold}.}
\label{tab:token_cost_se}
\begin{center}\begin{small}\setlength{\tabcolsep}{5.5pt}\begin{tabular}{lccc}
\toprule
\multirow{2}{*}{Method} & \multicolumn{3}{c}{Target MSE (Uniform budget $b$)} \\
\cmidrule(lr){2-4}
 & 10 & 25 & 100 \\
\midrule
Uniform         & $10.00\,{\scriptstyle\pm 0.00}$ & $25.00\,{\scriptstyle\pm 0.00}$ & $100.00\,{\scriptstyle\pm 0.00}$ \\
Oracle          & $6.09\,{\scriptstyle\pm 0.00}$  & $14.71\,{\scriptstyle\pm 0.00}$ & $57.81\,{\scriptstyle\pm 0.00}$  \\
\midrule
HBN             & $9.36\,{\scriptstyle\pm 0.00}$  & $21.57\,{\scriptstyle\pm 0.00}$ & $77.86\,{\scriptstyle\pm 0.01}$  \\
2-stage Neyman  & $9.78\,{\scriptstyle\pm 0.00}$  & $24.18\,{\scriptstyle\pm 0.00}$ & $95.46\,{\scriptstyle\pm 0.00}$  \\
TS-Neyman       & $10.60\,{\scriptstyle\pm 0.00}$ & $24.38\,{\scriptstyle\pm 0.00}$ & $83.21\,{\scriptstyle\pm 0.00}$  \\
MMNA (ours)     & $\mathbf{8.37}\,{\scriptstyle\pm 0.00}$ & $\mathbf{19.73}\,{\scriptstyle\pm 0.00}$ & $\mathbf{74.40}\,{\scriptstyle\pm 0.01}$ \\
\bottomrule
\end{tabular}\end{small}\end{center}
\end{table}

\begin{table}[t]
\caption{Normalized MSE comparison under the cold-start setting across different evaluation budgets $b$ (with standard error). Best results (excluding Oracle) are in \textbf{bold}.}
\label{tab:cold_start_se}
\begin{center}\begin{small}\setlength{\tabcolsep}{5.5pt}\begin{tabular}{lccccc}
\toprule
\multirow{2}{*}{Method} & \multicolumn{5}{c}{Evaluation budget $b$} \\
\cmidrule(lr){2-6}
 & 8 & 16 & 32 & 64 & 128 \\
\midrule
Uniform        & \multicolumn{5}{c}{$1.000\,{\scriptstyle\pm 0.000}$} \\
Oracle         & $0.561\,{\scriptstyle\pm 0.000}$ & $0.550\,{\scriptstyle\pm 0.000}$ & $0.545\,{\scriptstyle\pm 0.000}$ & $0.542\,{\scriptstyle\pm 0.000}$ & $0.541\,{\scriptstyle\pm 0.000}$ \\
\midrule
HBN            & $0.925\,{\scriptstyle\pm 0.000}$ & $0.870\,{\scriptstyle\pm 0.000}$ & $0.813\,{\scriptstyle\pm 0.000}$ & $0.760\,{\scriptstyle\pm 0.000}$ & $0.715\,{\scriptstyle\pm 0.000}$ \\
2-stage Neyman & $0.964\,{\scriptstyle\pm 0.000}$ & $0.950\,{\scriptstyle\pm 0.000}$ & $0.944\,{\scriptstyle\pm 0.000}$ & $0.939\,{\scriptstyle\pm 0.000}$ & $0.931\,{\scriptstyle\pm 0.000}$ \\
TS-Neyman      & $1.023\,{\scriptstyle\pm 0.005}$ & $1.002\,{\scriptstyle\pm 0.005}$ & $0.941\,{\scriptstyle\pm 0.004}$ & $0.861\,{\scriptstyle\pm 0.004}$ & $0.785\,{\scriptstyle\pm 0.004}$ \\
MMNA (ours)    & $\mathbf{0.798}\,{\scriptstyle\pm 0.000}$ & $\mathbf{0.754}\,{\scriptstyle\pm 0.000}$ & $\mathbf{0.715}\,{\scriptstyle\pm 0.000}$ & $\mathbf{0.682}\,{\scriptstyle\pm 0.000}$ & $\mathbf{0.652}\,{\scriptstyle\pm 0.000}$ \\
\bottomrule
\end{tabular}\end{small}\end{center}
\end{table}

\begin{table}[t]
\caption{Ablation study of the three-stage design across different evaluation budgets $b$ (normalized MSE) (with standard error). Best results are in \textbf{bold}.}
\label{tab:ablation_result_se}
\begin{center}\begin{small}\setlength{\tabcolsep}{5.5pt}
\begin{tabular}{lccccc}
\toprule
\multirow{2}{*}{Variant} & \multicolumn{5}{c}{Evaluation budget $b$} \\
\cmidrule(lr){2-6}
 & 8 & 16 & 32 & 64 & 128 \\
\midrule
W/o stage 1     & $0.808\,{\scriptstyle\pm 0.000}$ & $0.783\,{\scriptstyle\pm 0.000}$ & $0.747\,{\scriptstyle\pm 0.000}$ & $0.711\,{\scriptstyle\pm 0.000}$ & $0.690\,{\scriptstyle\pm 0.000}$ \\
W/o stage 2     & $0.828\,{\scriptstyle\pm 0.000}$ & $0.820\,{\scriptstyle\pm 0.001}$ & $0.821\,{\scriptstyle\pm 0.001}$ & $0.827\,{\scriptstyle\pm 0.001}$ & $0.838\,{\scriptstyle\pm 0.001}$ \\
All 3 stages    & $\mathbf{0.790}\,{\scriptstyle\pm 0.000}$ & $\mathbf{0.751}\,{\scriptstyle\pm 0.000}$ & $\mathbf{0.711}\,{\scriptstyle\pm 0.000}$ & $\mathbf{0.682}\,{\scriptstyle\pm 0.000}$ & $\mathbf{0.658}\,{\scriptstyle\pm 0.000}$ \\
\bottomrule
\end{tabular}
\end{small}
\end{center}
\end{table}

\begin{table}[t]
\caption{Normalized MSE comparison between MAP estimation and numerical integration over $\eta_m$ and $(\theta_m, \eta_m)$ across different evaluation budgets $b$ (with standard error).}
\label{tab:ablation_MAP_se}
\begin{center}\begin{small}\setlength{\tabcolsep}{4.5pt}\begin{tabular}{lccccc}
\toprule
\multirow{2}{*}{Method} & \multicolumn{5}{c}{Evaluation budget $b$} \\
\cmidrule(lr){2-6}
 & 8 & 16 & 32 & 64 & 128 \\
\midrule
MAP                             & $0.7902\,{\scriptstyle\pm 0.0001}$ & $0.7507\,{\scriptstyle\pm 0.0001}$ & $0.7105\,{\scriptstyle\pm 0.0001}$ & $0.6815\,{\scriptstyle\pm 0.0001}$ & $0.6579\,{\scriptstyle\pm 0.0001}$ \\
Integrate on $\eta_m$           & $0.7895\,{\scriptstyle\pm 0.0001}$ & $0.7502\,{\scriptstyle\pm 0.0001}$ & $0.7102\,{\scriptstyle\pm 0.0001}$ & $0.6813\,{\scriptstyle\pm 0.0001}$ & $0.6578\,{\scriptstyle\pm 0.0001}$ \\
Integrate on $\theta_m,\eta_m$  & $0.7888\,{\scriptstyle\pm 0.0001}$ & $0.7495\,{\scriptstyle\pm 0.0001}$ & $0.7096\,{\scriptstyle\pm 0.0001}$ & $0.6808\,{\scriptstyle\pm 0.0001}$ & $0.6576\,{\scriptstyle\pm 0.0001}$ \\
\bottomrule
\end{tabular}\end{small}\end{center}
\end{table}

\begin{table}[t]
\caption{Weighted token cost (1:5 input-to-output cost ratio, expressed in equivalent uniform budget) required to reach the same MSE as Uniform at $b \in \{10, 25, 100\}$ (with standard error). Best results (excluding Oracle) are in \textbf{bold}.}
\label{tab:token_cost_weighted}
\begin{center}\begin{small}\setlength{\tabcolsep}{4.5pt}\begin{tabular}{lccc}
\toprule
\multirow{2}{*}{Method} & \multicolumn{3}{c}{Target MSE (Uniform budget $b$)} \\
\cmidrule(lr){2-4}
 & 10 & 25 & 100 \\
\midrule
Uniform         & $10.00\,{\scriptstyle\pm 0.00}$ & $25.00\,{\scriptstyle\pm 0.00}$ & $100.00\,{\scriptstyle\pm 0.00}$ \\
Oracle          & $6.18\,{\scriptstyle\pm 0.00}$  & $14.94\,{\scriptstyle\pm 0.00}$ & $58.77\,{\scriptstyle\pm 0.00}$  \\
\midrule
HBN             & $9.38\,{\scriptstyle\pm 0.00}$  & $21.68\,{\scriptstyle\pm 0.00}$ & $78.51\,{\scriptstyle\pm 0.01}$  \\
2-stage Neyman  & $9.80\,{\scriptstyle\pm 0.00}$  & $24.22\,{\scriptstyle\pm 0.00}$ & $95.69\,{\scriptstyle\pm 0.00}$  \\
TS-Neyman       & $10.63\,{\scriptstyle\pm 0.00}$ & $24.49\,{\scriptstyle\pm 0.00}$ & $83.90\,{\scriptstyle\pm 0.00}$  \\
MMNA (ours)     & $\mathbf{8.43}\,{\scriptstyle\pm 0.00}$ & $\mathbf{19.88}\,{\scriptstyle\pm 0.00}$ & $\mathbf{75.02}\,{\scriptstyle\pm 0.01}$ \\
\bottomrule
\end{tabular}\end{small}\end{center}
\end{table}

\begin{table}[t]
\caption{Per-dataset normalized MSE (Uniform $= 1$) at $b=8$, averaged over the 5 held-out test models (with standard error). Datasets marked with $^*$ belong to the training split. Best results (excluding Oracle) are in \textbf{bold}.}
\label{tab:breakdown_dataset}
\begin{center}\begin{small}\setlength{\tabcolsep}{4.5pt}\begin{tabular}{lccccc}
\toprule
Dataset & Oracle & HBN & 2-stage Neyman & TS-Neyman & MMNA (ours) \\
\midrule
MMLU-Pro (Non-STEM)$^*$ & $0.4867\,{\scriptstyle\pm 0.0000}$ & $0.9121\,{\scriptstyle\pm 0.0004}$ & $0.9618\,{\scriptstyle\pm 0.0004}$ & $1.0794\,{\scriptstyle\pm 0.0146}$ & $\mathbf{0.7893}\,{\scriptstyle\pm 0.0005}$ \\
BigCodeBench-Instruct  & $0.4138\,{\scriptstyle\pm 0.0000}$ & $0.8860\,{\scriptstyle\pm 0.0005}$ & $0.9340\,{\scriptstyle\pm 0.0005}$ & $0.9027\,{\scriptstyle\pm 0.0132}$ & $\mathbf{0.6993}\,{\scriptstyle\pm 0.0005}$ \\
LiveCodeBench$^*$      & $0.5106\,{\scriptstyle\pm 0.0000}$ & $0.9142\,{\scriptstyle\pm 0.0005}$ & $0.9531\,{\scriptstyle\pm 0.0005}$ & $1.0382\,{\scriptstyle\pm 0.0145}$ & $\mathbf{0.7574}\,{\scriptstyle\pm 0.0003}$ \\
AIME$^*$               & $0.7156\,{\scriptstyle\pm 0.0000}$ & $0.9607\,{\scriptstyle\pm 0.0002}$ & $0.9923\,{\scriptstyle\pm 0.0003}$ & $1.2250\,{\scriptstyle\pm 0.0179}$ & $\mathbf{0.8888}\,{\scriptstyle\pm 0.0003}$ \\
BBEH (Causal)          & $0.5087\,{\scriptstyle\pm 0.0000}$ & $0.9101\,{\scriptstyle\pm 0.0004}$ & $0.9449\,{\scriptstyle\pm 0.0004}$ & $0.9327\,{\scriptstyle\pm 0.0119}$ & $\mathbf{0.7402}\,{\scriptstyle\pm 0.0003}$ \\
KOR-Bench (Puzzle)     & $0.5049\,{\scriptstyle\pm 0.0000}$ & $0.9182\,{\scriptstyle\pm 0.0004}$ & $0.9595\,{\scriptstyle\pm 0.0004}$ & $1.0294\,{\scriptstyle\pm 0.0146}$ & $\mathbf{0.7460}\,{\scriptstyle\pm 0.0003}$ \\
BBEH (Spatial)         & $0.7883\,{\scriptstyle\pm 0.0000}$ & $0.9697\,{\scriptstyle\pm 0.0002}$ & $0.9973\,{\scriptstyle\pm 0.0002}$ & $1.3218\,{\scriptstyle\pm 0.0179}$ & $\mathbf{0.9137}\,{\scriptstyle\pm 0.0003}$ \\
IFBench                & $0.6107\,{\scriptstyle\pm 0.0000}$ & $0.9361\,{\scriptstyle\pm 0.0003}$ & $0.9645\,{\scriptstyle\pm 0.0003}$ & $0.9394\,{\scriptstyle\pm 0.0136}$ & $\mathbf{0.8517}\,{\scriptstyle\pm 0.0003}$ \\
\bottomrule
\end{tabular}\end{small}\end{center}
\end{table}

\begin{table}[t]
\caption{Per-model normalized MSE (Uniform $= 1$) at $b=8$, averaged over the 5 held-out test datasets (with standard error). Models marked with $^*$ belong to the training split. Best results (excluding Oracle) are in \textbf{bold}.}
\label{tab:breakdown_model}
\begin{center}\begin{small}\setlength{\tabcolsep}{4.5pt}\begin{tabular}{lccccc}
\toprule
Model & Oracle & HBN & 2-stage Neyman & TS-Neyman & MMNA (ours) \\
\midrule
Qwen3.7-Flash                & $0.5550\,{\scriptstyle\pm 0.0000}$ & $0.9223\,{\scriptstyle\pm 0.0004}$ & $0.9609\,{\scriptstyle\pm 0.0003}$ & $0.9807\,{\scriptstyle\pm 0.0150}$ & $\mathbf{0.8060}\,{\scriptstyle\pm 0.0005}$ \\
MiniMax-M3.1-Flash           & $0.6136\,{\scriptstyle\pm 0.0000}$ & $0.9336\,{\scriptstyle\pm 0.0003}$ & $0.9640\,{\scriptstyle\pm 0.0003}$ & $1.1546\,{\scriptstyle\pm 0.0160}$ & $\mathbf{0.8225}\,{\scriptstyle\pm 0.0003}$ \\
GLM-5.3                      & $0.5205\,{\scriptstyle\pm 0.0000}$ & $0.9162\,{\scriptstyle\pm 0.0004}$ & $0.9562\,{\scriptstyle\pm 0.0004}$ & $0.9234\,{\scriptstyle\pm 0.0132}$ & $\mathbf{0.7482}\,{\scriptstyle\pm 0.0003}$ \\
GLM-5.3-Flash$^*$            & $0.5939\,{\scriptstyle\pm 0.0000}$ & $0.9420\,{\scriptstyle\pm 0.0004}$ & $0.9819\,{\scriptstyle\pm 0.0005}$ & $0.9708\,{\scriptstyle\pm 0.0132}$ & $\mathbf{0.8006}\,{\scriptstyle\pm 0.0003}$ \\
DeepSeek-V4.1-Flash-1017$^*$ & $0.4580\,{\scriptstyle\pm 0.0000}$ & $0.9018\,{\scriptstyle\pm 0.0006}$ & $0.9543\,{\scriptstyle\pm 0.0005}$ & $1.0846\,{\scriptstyle\pm 0.0139}$ & $\mathbf{0.7113}\,{\scriptstyle\pm 0.0004}$ \\
DeepSeek-V4-Flash-0731$^*$   & $0.5578\,{\scriptstyle\pm 0.0000}$ & $0.9248\,{\scriptstyle\pm 0.0005}$ & $0.9663\,{\scriptstyle\pm 0.0005}$ & $1.0070\,{\scriptstyle\pm 0.0138}$ & $\mathbf{0.8022}\,{\scriptstyle\pm 0.0005}$ \\
Qwen3.8-Flash$^*$            & $0.6153\,{\scriptstyle\pm 0.0000}$ & $0.9362\,{\scriptstyle\pm 0.0004}$ & $0.9708\,{\scriptstyle\pm 0.0003}$ & $1.0706\,{\scriptstyle\pm 0.0153}$ & $\mathbf{0.8398}\,{\scriptstyle\pm 0.0003}$ \\
Model A                      & $0.5646\,{\scriptstyle\pm 0.0000}$ & $0.9231\,{\scriptstyle\pm 0.0003}$ & $0.9573\,{\scriptstyle\pm 0.0003}$ & $1.0171\,{\scriptstyle\pm 0.0149}$ & $\mathbf{0.7848}\,{\scriptstyle\pm 0.0003}$ \\
Model B                      & $0.5728\,{\scriptstyle\pm 0.0000}$ & $0.9249\,{\scriptstyle\pm 0.0003}$ & $0.9618\,{\scriptstyle\pm 0.0004}$ & $1.0502\,{\scriptstyle\pm 0.0144}$ & $\mathbf{0.7892}\,{\scriptstyle\pm 0.0003}$ \\
\bottomrule
\end{tabular}\end{small}\end{center}
\end{table}
\section{Toolkit Overview and Variance Estimation}
\label{sec:toolkit}

\subsection{Toolkit Overview}

We provide our efficient evaluation library in the \texttt{lib} branch of our public repository (\url{https://github.com/THU-Agent/efficient-agent-eval-pub}), which packages the implementation of our algorithm. With only minor modifications to a standard evaluation pipeline, users can integrate MMNA to reduce evaluation variance. Usage examples for various benchmarks, including AIME, SWE-bench Lite, and Terminal-Bench 4.1, are provided under the \texttt{examples} directory. For details on hyperparameter selection and how the toolkit estimates variance, please refer to Appendices~\ref{subsec:hyperparameter} and~\ref{subsec:var_estimation}, respectively.

\subsection{Variance Estimation}
\label{subsec:var_estimation}

We estimate the variance of the estimator $\widehat\mu$ as follows. Let $Y^{(3)}_{i,j}$ denote the $j$-th outcome for item $i$ in the third stage, $c_i \ge 1$ denote the third-stage sample count for item $i$, $r_i = \sum_{j=1}^{c_i} Y^{(3)}_{i,j}$ denote the number of passing samples in the third stage, and $\widehat\mu^{(2)}_i$ denote the pass rate of item $i$ estimated by the IRT model after the second stage. We estimate the response variance of each item as
$$
\widehat\sigma_i^2=\begin{cases}
\widehat\mu^{(2)}_i\ab(1-\widehat\mu^{(2)}_i) & c_i=1 \\
\dfrac{r_i(c_i-r_i)}{c_i(c_i-1)} & c_i \ge 2
\end{cases}
$$
We then obtain the variance estimate for $\widehat\mu$ as
$$
\widehat\sigma^2=\dfrac{1}{n^2}\sum_{t=1}^{s}\widehat\sigma_{I_t}^2a_t^2
$$
and construct the $95\%$ confidence interval $[\widehat\mu-1.96\widehat\sigma, \widehat\mu+1.96\widehat\sigma]$. In Table~\ref{tab:ci_coverage}, we evaluate the coverage of this confidence interval across all datasets and models and compare it with the confidence interval derived from Uniform. The following proposition gives a sufficient condition for this variance estimator to be strictly unbiased. Our toolkit therefore allows setting a lower bound on the third-stage sample count $c_i$ to guarantee unbiased variance estimation.

\begin{proposition}
    If $c_i \ge 2$ for all $i$, then $\widehat\sigma^2$ is an unbiased estimator of the variance of $\widehat\mu$ with $\E\ab(\widehat\sigma^2) = \var(\widehat\mu)$.
\end{proposition}

\begin{proof}
    Let $\F^{(2)}$ denote all historical information prior to the start of the third stage. The selected items $I_t$ and weights $a_t$ across all three stages (as well as the third-stage sample counts $c_i$) are determined by the first two stages and are therefore $\F^{(2)}$-measurable. Conditioned on $\F^{(2)}$, the third-stage outcomes $Y^{(3)}_{i,1},\dots,Y^{(3)}_{i,c_i}$ are i.i.d.\ draws from $\bern(p_i)$. When $c_i \ge 2$, the unbiasedness of the sample variance for i.i.d.\ observations gives
    $$
    \E\ab(\widehat\sigma_i^2 \mid \F^{(2)}) = \E\ab(\dfrac{r_i(c_i-r_i)}{c_i(c_i-1)}\,\Big|\,\F^{(2)}) = p_i(1-p_i)
    $$
    Taking the conditional expectation of $\widehat\sigma^2$ given $\F^{(2)}$ yields
    $$
    \E\ab(\widehat\sigma^2 \mid \F^{(2)}) = \dfrac{1}{n^2}\sum_{t=1}^{s} a_t^2\E\ab(\widehat\sigma_{I_t}^2 \mid \F^{(2)}) = \dfrac{1}{n^2}\sum_{t=1}^{s} a_t^2 p_{I_t}(1-p_{I_t})
    $$
    Taking expectations on both sides by the law of total expectation gives
    $$
    \E(\widehat\sigma^2) = \dfrac{1}{n^2}\sum_{t=1}^{s} \E\ab(a_t^2 p_{I_t}(1-p_{I_t}))
    $$
    This matches the expression for $\var(\widehat\mu)$ given in \eqref{eq:optimize_object}.
\end{proof}

\begin{table}[t]
\caption{Empirical coverage and average width of $95\%$ confidence intervals across all datasets and models at different budgets $b$.}
\label{tab:ci_coverage}
\begin{center} \begin{small} \setlength{\tabcolsep}{5pt} \begin{tabular}{cccccc}
\toprule
\multirow{2}{*}{Budget $b$} & \multicolumn{2}{c}{95\% CI Coverage (\%)} & \multicolumn{2}{c}{Mean CI Width ($\times 10^{-2}$)} & \multirow{2}{*}{Width Reduction} \\
\cmidrule(lr){2-3} \cmidrule(lr){4-5}
 & MMNA (ours) & Uniform & MMNA (ours) & Uniform & \\
\midrule
8   & 95.55 & 95.51 & 2.4645 & 2.6887 & 8.34\%  \\
16  & 95.90 & 95.59 & 1.6860 & 1.9030 & 11.40\% \\
32  & 95.74 & 94.77 & 1.1582 & 1.3467 & 13.99\% \\
64  & 94.84 & 94.53 & 0.7985 & 0.9524 & 16.16\% \\
128 & 96.05 & 95.55 & 0.5536 & 0.6734 & 17.80\% \\
\bottomrule
\end{tabular} \end{small} \end{center}
\end{table}

\section{Extension to Non-Binary Outcomes}
\label{sec:non_binary}

%
%
%

We further explore extending our method to non-binary outcomes in $[0,1]$ by modeling the ratio of the variance to its maximum possible value. Specifically, we jointly learn the mean and variance as
$$
\begin{aligned}
\mu&=\sigma(\alpha_q^\top\theta_m)\\
s^2&=\mu(1-\mu)\cdot \sigma(\lambda_q\alpha_q^\top(I+\varepsilon W)\theta_m)
\end{aligned}
$$
We evaluate this extension on BigCodeBench-Instruct and LiveCodeBench using the fraction of passed test cases as the outcome (whereas the original binary outcome indicates whether all test cases are passed). We do not split the datasets into training and test sets while keeping the previous model split. As shown in Table~\ref{tab:nonbinary_mse}, our method still improves over two-stage Neyman allocation, although the gains are smaller than in the binary setting.

\begin{figure}[ht]
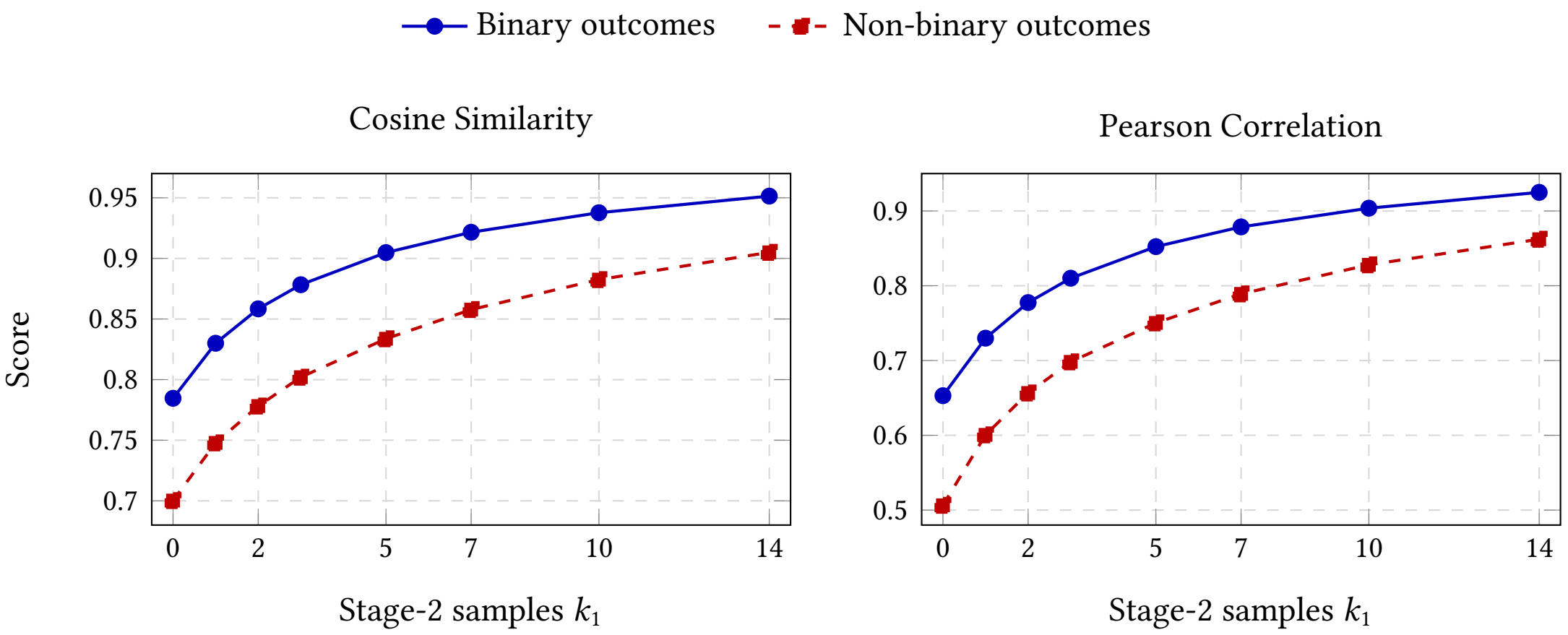

\centering
\begin{lineplots}[
    xlabel={Stage-2 samples $k_1$},
    xmin=-0.5, xmax=14.5,
    xtick={0,2,5,7,10,14},
]
    \nextgroupplot[
        title={Cosine Similarity},
        ylabel={Score},
        ymin=0.68, ymax=0.97,
        ytick={0.70,0.75,0.80,0.85,0.90,0.95},
        shared legend,
    ]
    \addplot+ coordinates { (0,0.7846) (1,0.8300) (2,0.8584) (3,0.8783) (5,0.9048) (7,0.9216) (10,0.9377) (14,0.9514)};
    \addlegendentry{Binary outcomes}
    \addplot+ coordinates {(0,0.7002) (1,0.7478) (2,0.7782) (3,0.8020) (5,0.8337) (7,0.8578) (10,0.8825) (14,0.9050)};
    \addlegendentry{Non-binary outcomes}

    \nextgroupplot[
        title={Pearson Correlation},
        ymin=0.48, ymax=0.95,
        ytick={0.50,0.60,0.70,0.80,0.90},
    ]
    \addplot+ coordinates {(0,0.6530) (1,0.7299) (2,0.7775) (3,0.8101) (5,0.8523) (7,0.8787) (10,0.9037) (14,0.9249)};
    \addplot+ coordinates {(0,0.5064) (1,0.6006) (2,0.6566) (3,0.6982) (5,0.7503) (7,0.7891) (10,0.8280) (14,0.8622)};
\end{lineplots}
\caption{Comparison of per-item standard deviation estimation accuracy between binary and non-binary outcomes as a function of $k_1$, measured by cosine similarity (left) and Pearson correlation (right).}
\label{fig:nonbinary_var_accuracy}
\end{figure}

Our analysis points to a straightforward cause: variance estimation is less accurate for non-binary outcomes than for binary ones. Figure~\ref{fig:nonbinary_var_accuracy} shows the cosine similarity and Pearson correlation between the IRT-estimated variances and the ground truth across different values of the second-stage sample count $k_1$ with $k_0=64$ fixed.

\begin{table}[ht]
\caption{Normalized MSE (Uniform $= 1$) on non-binary test-case pass rates averaged over BigCodeBench-Instruct and LiveCodeBench across the 5 held-out test models. Best results (excluding Oracle) are in \textbf{bold}.}
\label{tab:nonbinary_mse}
\begin{center}
\begin{small}
\setlength{\tabcolsep}{6pt}
\begin{tabular}{lccc}
\toprule
Method & $b=8$ & $b=16$ & $b=32$ \\
\midrule
Uniform        &       & 1.000 &       \\
Oracle         & 0.556 & 0.547 & 0.543 \\
\midrule
2-stage Neyman & 0.912 & 0.859 & 0.801 \\
MMNA (ours)           & 0.839 & 0.788 & 0.740 \\
\bottomrule
\end{tabular}
\end{small}
\end{center}
\end{table}

\end{document}